\pdfoutput=1

\documentclass[10pt,twocolumn,letterpaper]{article}

\usepackage[pagenumbers]{cvpr} %

\definecolor{cvprblue}{rgb}{0.21,0.49,0.74}
\usepackage[pagebackref,breaklinks,colorlinks,allcolors=cvprblue]{hyperref}

\usepackage{multirow}
\usepackage{array}
\usepackage{makecell}
\usepackage{tabularx}
\usepackage{colortbl} %

\usepackage[percent]{overpic}
\usepackage{pict2e}
\usepackage{titletoc}

\def\confName{CVPR}
\def\confYear{2027}

\title{3D-Forensics: Spectral Detection of NeRF and 3D Gaussian Splatting Synthesis}

\author{
Suhyeon Ha$^{1}$ \quad
Woobin Im$^{2}$ \quad
Woo Jae Kim$^{1}$ \quad
Joonsung Jeon$^{1}$ \quad
Sooel Son$^{1}$ \quad
Sung-eui Yoon$^{1}$\\[2mm]
$^{1}$KAIST \qquad\quad $^{2}$Samsung Electronics
}

\begin{document}
\maketitle
\begin{abstract}

Recent advances in 3D scene synthesis based on Neural Radiance Fields (NeRF) and 3D Gaussian Splatting (3DGS) raise concerns about their potential misuse in fraudulent operations, such as deepfake crimes involving photorealistic yet malicious face swapping and scene manipulation.
To counter this threat, we first ask whether rendered imagery carries an intrinsic spectral characteristic that separates it from camera-captured photographs. Our analysis across various NeRF/3DGS methods reveals that rendered images exhibit broad and variable spectral discrepancies, enabling reliable real-vs-rendered classification.
Second, building on these spectral cues, we demonstrate unmodified renders can be distinguished from manipulated ones across both NeRF and 3DGS editing methods.
To this end, we propose the first approach for learning compact one-dimensional spectral distributions, dubbed \textbf{3D-Forensics}, a lightweight spectral framework.
On the real-vs-rendered task, our detector reaches a mean accuracy of 95.06\%; on the rendered-vs-edited task, it attains 92.26\% mean accuracy.
We further propose a new benchmark tailored for NeRF/3DGS image forensics comprising \textbf{3D-Rends}, an 8k real-vs-rendered dataset across 72 scenes, and \textbf{3D-Fakes}, a 6k rendered-vs-edited dataset across 12 scenes, highlighting the promise of spectral analysis for preventing the misuse of photorealistic 3D synthesis.
\end{abstract}

\section{Introduction}
\label{sec:intro}

\begin{figure}[t!]
    \centering
\includegraphics[width=\linewidth, trim={0.1cm 5.7cm 11.2cm 0cm}, clip]{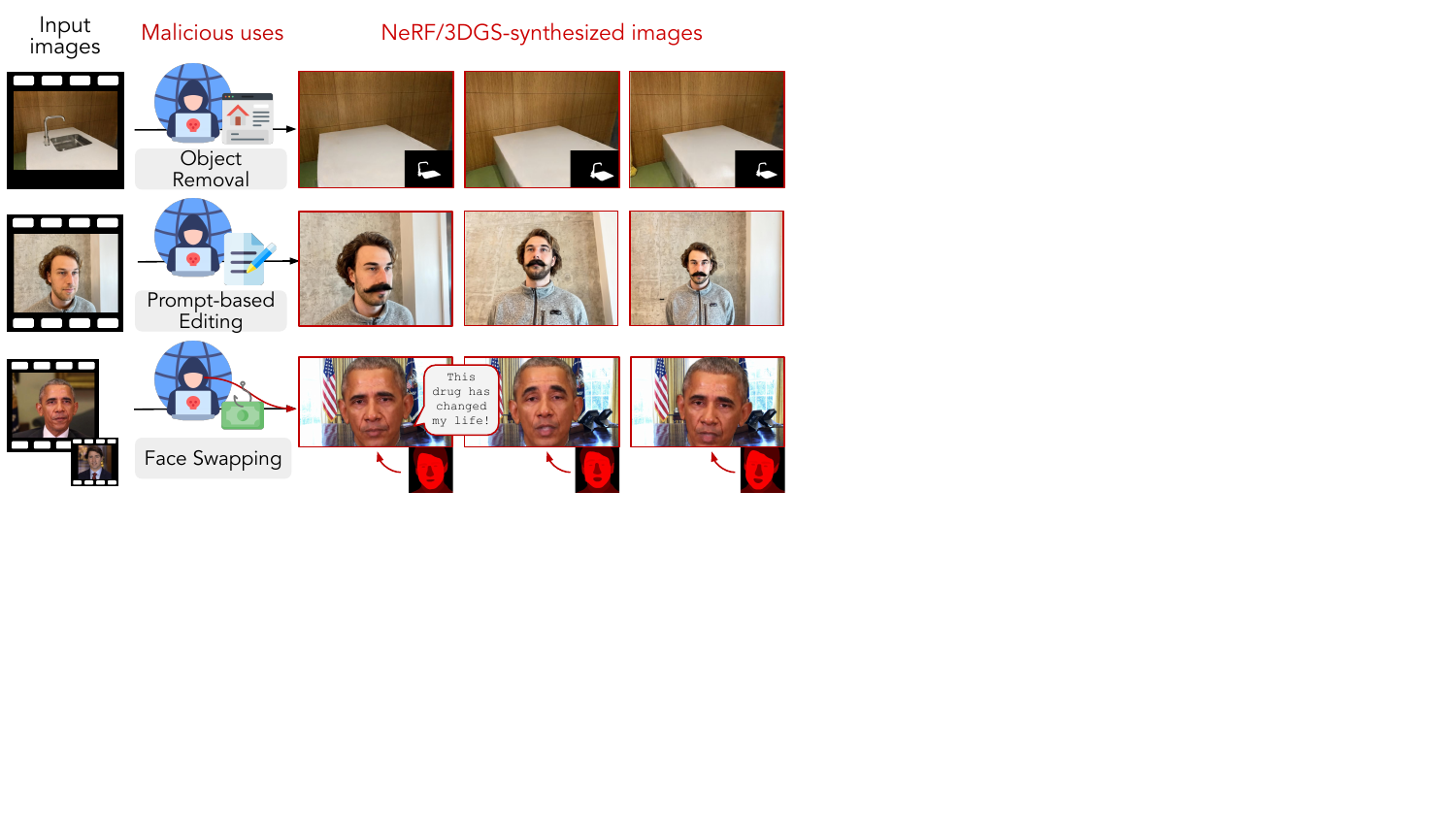}
    \caption{\textbf{Potential misuse scenarios exploiting NeRF- and 3DGS-based synthesis.} Left: Original input sources. Middle: Misuse scenarios, including object removal, prompt-based editing, and face swapping. Right: Photorealistic, manipulated images could be exploited for fraudulent or political manipulation~\cite{wonder_drugs, fake_election}, highlighting the need for preventive measures against such threats. We evaluate these scenarios in ~\cref{sec:results}.}
    \label{fig:misuse}
\end{figure}

Neural Radiance Fields (NeRF) and 3D Gaussian Splatting (3DGS) have established a new paradigm in image synthesis through 3D scene representations, especially enabling high-quality novel view synthesis with geometric consistency. A plethora of 3D-consistent modelings can not only represent real-world objects (\eg, human faces and scenes) but also synthesize and manipulate them~\cite{insta, spinnerf, gaussianeditor, igs2gs, splattingavatar}.

These 3D-based applications foster immersive and creative 3D scenes with sophisticated editing abilities; however, they can pose serious threats to digital content authenticity.
Notably, as illustrated in~\cref{fig:misuse}, state-of-the-art NeRF and 3DGS methods have introduced potentially risky applications that enable falsification and digital impersonation~\cite{wonder_drugs, fake_election}.
It has been shown that NeRF/3DGS-based scene editing~\cite{in2n, igs2gs} and inpainting~\cite{spinnerf, gaussianeditor} can produce visually plausible fabricated scene content, raising concerns about false impressions of authenticity.
Furthermore, recent advances in NeRF- and 3DGS-based facial modeling~\cite{nerface, insta, splattingavatar} have enabled real-time face swapping, which can be exploited for digital impersonation and identity fraud ~\cite{confcall, idcard}.

Despite its potential risks, detecting NeRF/3DGS-generated images has received relatively little attention.
The majority of existing studies have extensively explored detecting images produced by Convolutional Neural Networks (CNNs)~\cite{cnn}, Generative Adversarial Networks (GANs)~\cite{gans} and diffusion models (DMs)~\cite{ddim,ddpm,ldm}.
One of the key differences between these CNN-based models and NeRF/3DGS is that these 3D representation-based rendering pipelines do not employ upsampling operations, which are known to introduce specific spectral artifacts~\cite{upconv, facefreq, closercnngen, biasgen}.
This raises an important question: can existing methods effectively detect images generated by 3D neural rendering models, or is a new detection approach needed?

Our exploration reveals that no dedicated datasets exist for this purpose due to the lack of prior work on detecting images generated by NeRF/3DGS models. To address this, we present \textbf{3D-Rends} and \textbf{3D-Fakes} datasets consisting of $8k$ real-and-rendered and $6k$ rendered-and-edited images from various NeRF/3DGS-based models trained on complex real-world scenes and their corresponding camera-captured ground truth images. We design 3D-Rends to contain a wide range of state-of-the-art NeRF methods and 3D-Fakes to further include three manipulation types from both NeRF and 3DGS methods (\cref{tab:datasets}).

In response to the aforementioned question, we demonstrate that (1) existing classifiers designed for CNN-based generative networks (CNNs, GANs, and DMs) perform poorly on 3D-synthesized images, and (2) this is due to the broader and more variable spectral discrepancies produced by 3D representation-based methods compared to traditional generative models.

Therefore, we introduce \textbf{3D-Forensics}, a classification framework designed to distinguish between camera-captured, 3D-rendered, and 3D-edited.
Building on the observation that NeRF-generated images exhibit broad and variable discrepancies, we propose the first method for learning one-dimensional spectral distributions. By combining robust spectral representations with an attention mechanism, our approach attains strong discriminative capability in classifying 3D-based renderings and edits.
3D-Forensics achieves an average accuracy of 95.06\%, outperforming the traditional spectral distribution and image-based forgery detectors by 19\%.
Furthermore, our framework demonstrates robust detection performance for 3D-edited images, achieving over 92.26\% average accuracy across various manipulations.

To sum up, our contributions are as follows:

\begin{itemize}
\item We highlight the importance of forensic analysis for images rendered or edited by NeRF/3DGS-based models. To this end, we introduce \textbf{3D-Rends} and \textbf{3D-Fakes}, benchmark datasets containing real, 3D-rendered, and 3D-manipulated images for real-vs-rendered and rendered-vs-edited detection.
\item We propose \textbf{3D-Forensics}, a simple yet effective classification framework to detect both 3D renderings and edits by leveraging the wide and variable spectral discrepancies observed in 3D-synthetic images.
\item Our classifier attains mean accuracies of 95.06\% for real-vs-rendered detection and 92.26\% for rendered-vs-edited detection, outperforming previous forgery detectors by margins of over 19\% and 25\%, respectively.

\end{itemize}

\section{Related Work}
\label{sec:relatedwork}

\begin{figure*}[t!]
  \centering
  \begin{subfigure}[t]{0.49\linewidth}
    \centering
    \includegraphics[width=\linewidth, trim={0.2cm 0.2cm 0.2cm 0.2cm}, clip]{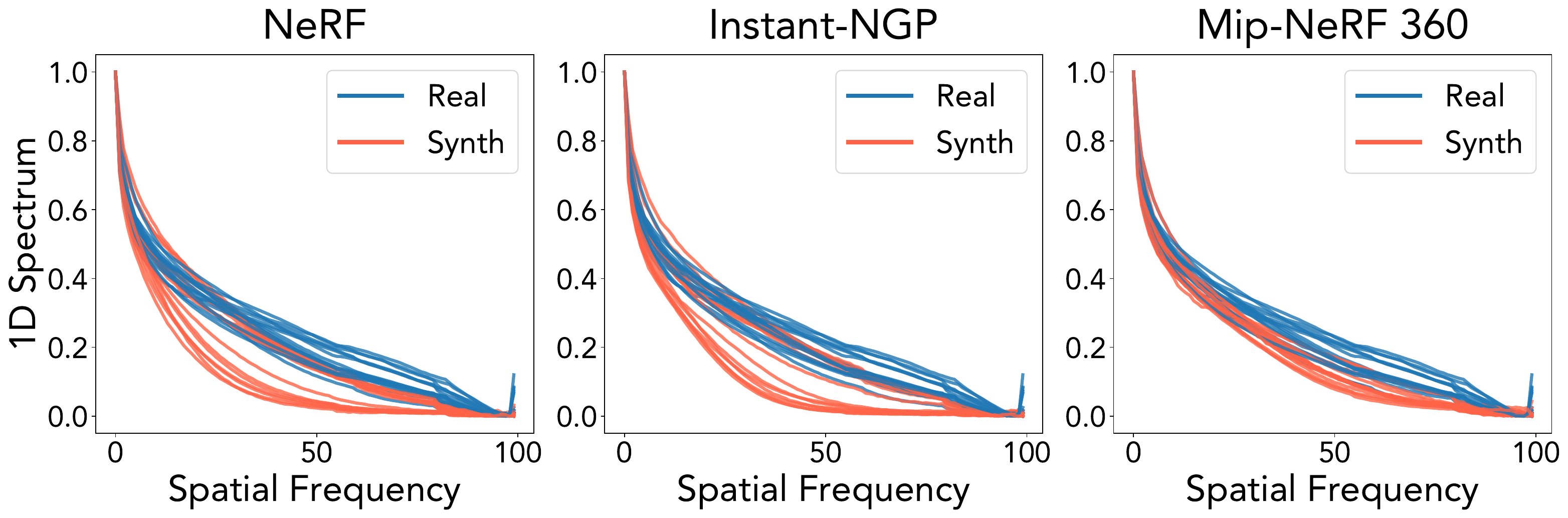}
    \caption{Comparison between real and synthesized images}
    \label{fig:allmethods}
  \end{subfigure}
  \hspace{1mm} %
  \begin{subfigure}[t]{0.49\linewidth}
    \centering
    \includegraphics[width=\linewidth, trim={0.2cm 0.2cm 0.2cm 0.2cm}, clip]{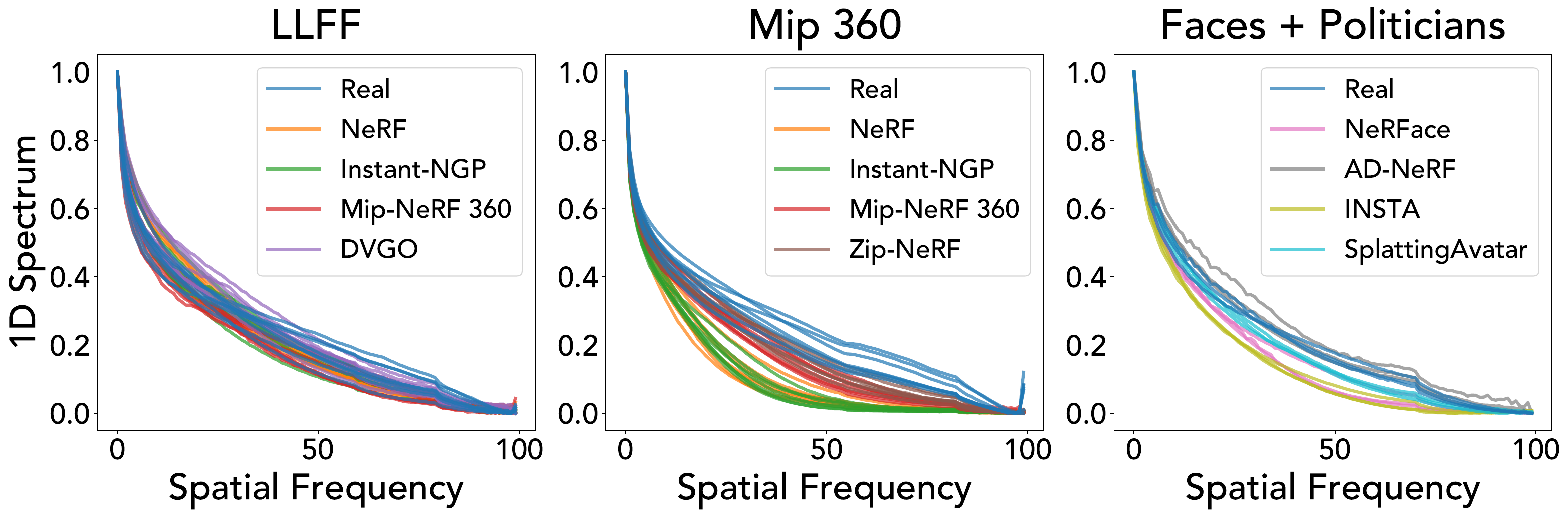}
    \caption{Comparison across different datasets}
    \label{fig:alldatasets}
  \end{subfigure}
  \caption{\textbf{Spectral distribution comparisons} between real (captured by cameras) and synthesized imagery (rendered from NeRF/3DGS-variants). (a) Scene-averaged spectral distributions for three NeRF-based methods (additional methods in the supplement), color-coded by real/synthesized labels. (b) Distributions for three dataset divisions, color-coded by specific method.}
  \label{fig:1d_nerfakes}
\end{figure*}

\subsection{Image Synthesis by 3D Representations}

Neural Radiance Fields (NeRF)~\cite{nerf} introduced a new paradigm of image synthesis using implicit modeling.
Scene optimization and geometry-awareness of NeRF-based methods~\cite{mipnerf360, nerface, adnerf, ingp} have led significant advancements in modeling and producing photorealistic images.
Advancements in NeRF variants have improved both rendering quality and efficiency. Mip-NeRF~\cite{mipnerf}, Mip-NeRF 360~\cite{mipnerf360}, and Zip-NeRF~\cite{zipnerf} use conical frustums for anti-aliased, high-detail rendering, while Instant-NGP~\cite{ingp} and DVGO~\cite{dvgo} adopt efficient hash-grid and voxel-grid representations to substantially reduce training time and enable real-time rendering. Beyond static scenes, NeRF-based methods have also been extended to dynamic and deformable objects, particularly in facial animation, with NeRFace~\cite{nerface}, AD-NeRF~\cite{adnerf} and INSTA~\cite{insta}.

Recently, 3D Gaussian Splatting (3DGS)~\cite{3dgs, splattingavatar, gaussianeditor, igs2gs} has emerged as a compelling alternative to NeRF, modeling a scene as an explicit set of anisotropic Gaussians rasterized in real time while achieving fast training and impressive rendering quality.

However, because NeRF and 3DGS render images directly from optimized 3D representations, their artifacts often differ from the CNN/GAN/diffusion artifacts assumed by existing detectors.
To address this, we propose a new detection method specifically tailored for images generated or modified by NeRF and 3DGS.

\subsection{Forgery Image Detection}
\noindent
\textbf{Image-based methods.}
Most existing forgery detection methods rely on large-scale training datasets or models with extensive parameters~\cite{ff++, cnndet, unidet, shadows, code}.
For instance, Wang~\etal~\cite{cnndet} demonstrate the effectiveness of fine-tuning ResNet-50~\cite{resnet} with 720k of real-vs-fake ProGAN~\cite{progan} images for identifying CNN- and GAN-generated images.
Ojha~\etal~\cite{unidet} increase the generalizability towards diffusion models by leveraging ViT-L~\cite{vit} pretrained CLIP~\cite{clip} features, using the same training dataset.
Baraldi~\etal~\cite{code} construct deepfake embeddings by contrasting global and local patches using 9.2 million diffusion-synthesized images.
In contrast, we propose a method that requires less than 8k training images utilizing efficient yet powerful spectral representations.

\noindent
\textbf{Frequency-based methods.}
The frequency domain has gained attention for its simplicity and effectiveness in detecting forgery images generated by Convolutional Neural Networks (CNNs), Autoencoders (AEs), Generative Adversarial Networks (GANs), or diffusion models~\cite{intriguing, biasgen, biasconvgan, facefreq, deepgen}.
Spectral artifacts in GAN-generated images are known to result from upsampling strategies in image decoders~\cite{biasgen}, which often fail to reproduce true spectral distributions, making them detectable by simple classifiers.
Zhang~\etal~\cite{autogan} simulate spectral artifacts in GAN-reconstructed images using autoencoders with different upsampling methods, while Frank~\etal~\cite{facefreq} show that the frequency domain is more effective than the spatial domain for identifying GAN-generated images.

One-dimensional spectral distributions, representing amplitude histograms from low to high frequencies, have proven effective in distinguishing real images from GAN-generated ones~\cite{deepgen, biasgen, upconv}, due to the statistical property of natural images~\cite{powerlaw}.
For instance, Dzanic~\etal~\cite{deepgen} use two decay parameters of these distributions to classify images, while Durall~\etal~\cite{upconv} introduce spectral regularization to address high-frequency distortions from upsampling.
Although these methods are effective for detecting GAN-generated images even with limited images, it is challenging to guarantee similar spectral artifacts appear in NeRF/3DGS-synthetic images because these 3D neural rendering models are built upon coordinate-based MLPs without upsampling operations.
In this work, we demonstrate the limitations of spectral distribution-based detectors designed for GANs when applied to NeRF/3DGS-generated images. This highlights the need for a novel approach to effectively detect NeRF/3DGS-synthesized images.

\section{Method}
\label{sec:method}

In this section, we introduce how to detect NeRF/3DGS-synthesized images using spectral analysis.
Unlike CNN/GAN/diffusion-based models, where spectral traces are often linked to upsampling operations, NeRF and 3DGS render from optimized 3D representations, motivating our analysis of spectral characteristics unique to 3D synthesis.
First, we discuss the concepts of the Fourier transform and azimuthal integration, which serve as the preprocessing steps for spectral detection (\cref{subsec:1dspectrum}).
Next, we analyze the discrepancy between real and synthesized images in the frequency domain (\cref{subsec:nerf_traces}).
Lastly, we introduce effective classifiers designed to detect 3D-rendered  and 3D-edited images in the frequency domain (\cref{subsec:learning}).

\begin{table*}[t!]
\centering
\resizebox{0.99\linewidth}{!}{
\begin{tabular}{llllcc}
\toprule
Dataset & Task & Split & Source Datasets / 3D Methods & \#Scenes & \#Images \\
\midrule
\multirow{2}{*}{\textbf{3D-Rends}}
& \multirow{2}{*}{Real-vs-rendered}
& Real
& Faces, LLFF, Mip-NeRF 360, Politicians
& 21 & 3,748 \\
&
& Renderings
& AD-NeRF, DVGO, Instant-NGP, INSTA, Mip-NeRF 360, NeRF, NeRFace, SplattingAvatar, Zip-NeRF
& 72 & 4,176 \\
\cmidrule(lr){3-6}
& & \textbf{Subtotal} & -- & \textbf{93} & \textbf{7,924} \\
\midrule
\multirow{3}{*}{\textbf{3D-Fakes}}
& \multirow{3}{*}{Rendered-vs-edited}
& Object-removal
& SPIn-NeRF, GaussianEditor
& 4 & 714 \\
&
& Prompt-edit
& Instruct-NeRF2NeRF, Instruct-GS2GS
& 4 & 1,288 \\
&
& Face-swap
& INSTA, SplattingAvatar
& 4 & 4,200 \\
\cmidrule(lr){3-6}
& & \textbf{Subtotal} & -- & \textbf{12} & \textbf{6,202} \\
\bottomrule
\end{tabular}
}
\caption{\textbf{Dataset composition.} The benchmark consists of \textbf{3D-Rends} and \textbf{3D-Fakes}. 3D-Rends contains real ($\mathcal{R}_\text{real}$) and NeRF/3DGS-rendered images ($\mathcal{N}_\text{rend}$) for real-vs-rendered detection, while 3D-Fakes contains paired 3D-rendered ($\mathcal{R}_\text{rend}$) and 3D-edited images ($\mathcal{N}_\text{edit}$) for rendered-vs-edited detection. Detailed dataset statistics are provided in the supplementary.}
\label{tab:datasets}
\end{table*}

\subsection{Preliminary}
\label{subsec:1dspectrum}

\textbf{Discrete Fourier Transform (DFT)} $\mathcal{F}(u,v)$ transforms a grayscale image $I\in\mathbb{R}^{H\times W}$ of size $H\times W$, into the frequency domain. The transformation is defined by the equation:
\begin{equation}
  \mathcal{F}(u,v)=\sum_{m=0}^{H-1}\sum_{n=0}^{W-1}I(m,n)\cdot e^{-i2\pi(\frac{u\cdot m}{H} + \frac{v\cdot n}{W})},
  \label{eq:fourier}
\end{equation}
where $u=0,1,\ldots,H-1$\; and $v=0,1,\ldots,W-1$.
This equation accounts for each pixel's contribution to the image's frequency components, facilitating the subsequent spectral analysis.

\noindent
\textbf{Azimuthal Integration} $\mathcal{G}(r)$ performs isotropic averaging of the 2D power spectrum across all orientations by integrating the squared magnitude of the DFT, $\mathcal{F}(u,v)$, along a circular path of radius $r$ within the frequency domain:
\begin{equation}
\mathcal{G}(r) = \frac{1}{2\pi} \int_{0}^{2\pi} |\mathcal{F}(r \cos\theta, r \sin\theta)|^2 d\theta,
\label{eq:azimuthal}
\end{equation}
where $r = 0, 1, ..., \left\lfloor \sqrt{(H/2)^2 + (W/2)^2} \right\rfloor$.
Here, \( r \) and \( \theta \) are polar coordinates, with \( r \) denoting the radial distance from the frequency domain's center and \( \theta \) representing the azimuthal angle.
Azimuthal integration captures the 1D spectral distribution of an image, serving as a raw spectral representation for our spectral forgery detection.

\subsection{Spectral Discrepancies in NeRF/3DGS}
\label{subsec:nerf_traces}
\cref{fig:1d_nerfakes} illustrates the scene-averaged spectral distributions for both real and NeRF/3DGS-rendered images with each line representing the mean distribution of an individual scene.
\cref{fig:allmethods} compare distributions by real and synthetic images, while \cref{fig:alldatasets} show spectral distributions across training dataset types.
The $x$-axis denotes the normalized frequency radius, and the $y$-axis shows the normalized azimuthally averaged power spectrum amplitude at each radius.

\noindent\textbf{Variable spectral discrepancies.}
We observe that the NeRF/3DGS-based methods exhibit spectral discrepancies spanning from middle to high frequencies, as illustrated in \cref{fig:allmethods}.
Additionally, \cref{fig:alldatasets} demonstrates scene-dependent variations, with each dataset presenting diverse spectral curves in both real and synthetic images.
These variations occur because NeRF/3DGS-generated images inherit the characteristics of their source scenes, faithfully replicating them through scene optimization and 3D structure understanding.

\noindent\textbf{Comparison with generative models.}
Images generated by CNN-based networks are known to typically exhibit high peaks in narrow high-frequency bands~\cite{upconv, deepgen, closercnngen, biasgen}.
The previous methods utilizing global spectra~\cite{upconv, closercnngen, biasgen} and decaying rate within narrow bandwidth of interest~\cite{deepgen} perform well across GAN variants and may work adequately in some NeRF/3DGS-synthetic cases; however, this reduces robustness and generalizability across variants.
Previous methods~\cite{deepgen, upconv} produce degenerated results when applied to unknown NeRF/3DGS-variants, as quantitatively shown in our experimental comparisons between cross-method (\cref{tab:cross_method_comparison}) and cross-scene evaluation (\cref{tab:cross_scene_comparison}).

\noindent\textbf{Robust spectral representations.}
Based on these observations of variable, wide-ranging scene-by-scene spectral discrepancies, we propose, to the best of our knowledge, the first approach for learning these distributions as efficient representations in an end-to-end manner to effectively distinguish NeRF/3DGS-synthetic images across its variants.

\subsection{Learning on Spectral Distribution}
\label{subsec:learning}

\begin{figure}[t!]
    \centering
    \includegraphics[width=\linewidth, trim={0cm 14.7cm 21cm 2.2cm}, clip]{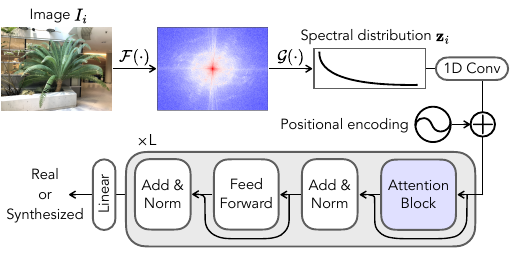}
    \caption{\textbf{Overall framework.} The input image \( I_i \) is transformed into its spectral representation \( \mathbf{z}_i \) using Discrete Fourier Transform \( \mathcal{F}(\cdot) \) and Azimuthal Integration \( \mathcal{G}(\cdot) \), before being processed by Transformers. The resulting spectral deep embeddings \( \mathbf{Z}^{L} \) are then classified as either real or synthesized through a linear layer.
}
\vspace{-3mm}
\label{fig:framework}
\end{figure}

Based on the spectral analysis of NeRF/3DGS images, we propose a framework to distinguish the rendered images from the original ones (\cref{fig:framework}).
Our goal is to learn a classifier $f_\theta: I \rightarrow \{0, 1\}$ given an image $I\in \mathbb{R}^{H\times W \times 3}$, which predicts if the image is real (\ie, $0$) or synthesized (\ie, $1$).

\subsubsection{Spectral Preprocessing}
Given a training dataset $(I_i, y_i) \in \mathcal{D}$, we transform the dataset into a feature space by the Fourier transform $\mathcal{F}(\cdot)$ (\cref{eq:fourier}). Then we apply Azimuthal integration $\mathcal{G}(\cdot)$ (\cref{eq:azimuthal}), as detailed in \cref{subsec:1dspectrum}, to acquire the compact one-dimensional spectrum. Here, we denote the 1D spectrum of the image \( I_i \) as \( \mathbf{z}_i = \mathcal{G}(\mathcal{F}(I_i)) \in \mathbb{R}^T \), where $T$ denotes the length of the spectrum, and its label as \( y_i \in \{0, 1\} \); the resulting dataset of the spectral preprocessing is defined by $(\mathbf{z}_i, y_i) \in \mathcal{D}_\text{spectral}$.
All training datasets are normalized by subtracting the mean and scaling to unit variance.

\subsubsection{Learning with Shallow Transformer}
We propose an end-to-end training approach for 1D spectra to capture versatile patterns of 3D rendering pipelines' spectral discrepancies.
The input spectrum $\mathbf{z}$ with length $T$ is first transformed into deep features $\mathbf{Z}'$ with dimension $d$ using 1D convolution.
Then, we enhance the feature representation of raw spectrum $\mathbf{z}$ by incorporating sinusoidal positional encoding~\cite{transformer}, resulting in $\mathbf{Z}^0 = \mathbf{Z}' + \text{Pos}(\mathbf{z})$.
The spectral deep feature $\mathbf{Z}^0\in\mathbb{R}^{d\times T}$ is processed through a stack of $L$  encoder layers:
\begin{equation}
\mathbf{Z}^{l}=\text{LayerNorm}(\text{AttentionBlock}(\mathbf{Z}^{l-1})+\mathbf{Z}^{l-1}),
\end{equation}
where $\mathbf{Z}^{l}$ denotes the output of the $l$-th layer.
While the $\text{AttentionBlock}$ can be implemented with various attention mechanisms~\cite{pyraformer, reformer, timesnet}, we use Pyraformer~\cite{pyraformer} in our framework.
Comparisons with alternative attention blocks are provided in \cref{tab:ablation}.

Then, given spectral deep features $\mathbf{Z}^{L}\in\mathbb{R}^{D\times T}$, where $D$ denotes output feature dimension, as extracted from shallow Transformer encoders, we employ a linear classifier to perform the final classification.
This classifier is defined as a mapping from $\mathbb{R}^{D\times T}$ to $\mathbb{R}^2$, where the output corresponds to the two classes (real-vs-rendered and rendered-vs-edited images).
The linear layer is trained end-to-end with the Transformer architecture by minimizing the binary cross-entropy loss.

\section{Datasets}

As summarized in \cref{tab:datasets}, we propose a new benchmark consisting of two datasets, 3D-Rends and 3D-Fakes, for forgery detection in images generated from 3D representations.
\textbf{3D-Rends} is designed for \emph{real-vs-rendered} detection and contains 7,924 images, including real imagery and NeRF-rendered imagery across 72 object and face scenes.
\textbf{3D-Fakes} is designed for \emph{rendered-vs-edited} detection and contains 6,202 images generated by NeRF- and 3DGS-based editing methods across 12 object and face scenes.

The real-vs-rendered task aims to determine whether an image is camera-captured or network-generated. In contrast, the rendered-vs-edited task focuses on verifying whether a rendered image has been manipulated, thereby addressing potential misuse of editable 3D representations.
In this section, we describe the key design considerations for constructing high-quality rendered and edited imagery, as well as the overall dataset composition.

\subsection{Collection of 3D-Synthesized Images}
\label{sec:collect_nerf}

\begin{figure*}[t]
    \centering
    \captionsetup{type=figure}
    \begin{subfigure}[b]{0.32\textwidth}
        \centering
        \begin{overpic}[width=\textwidth]{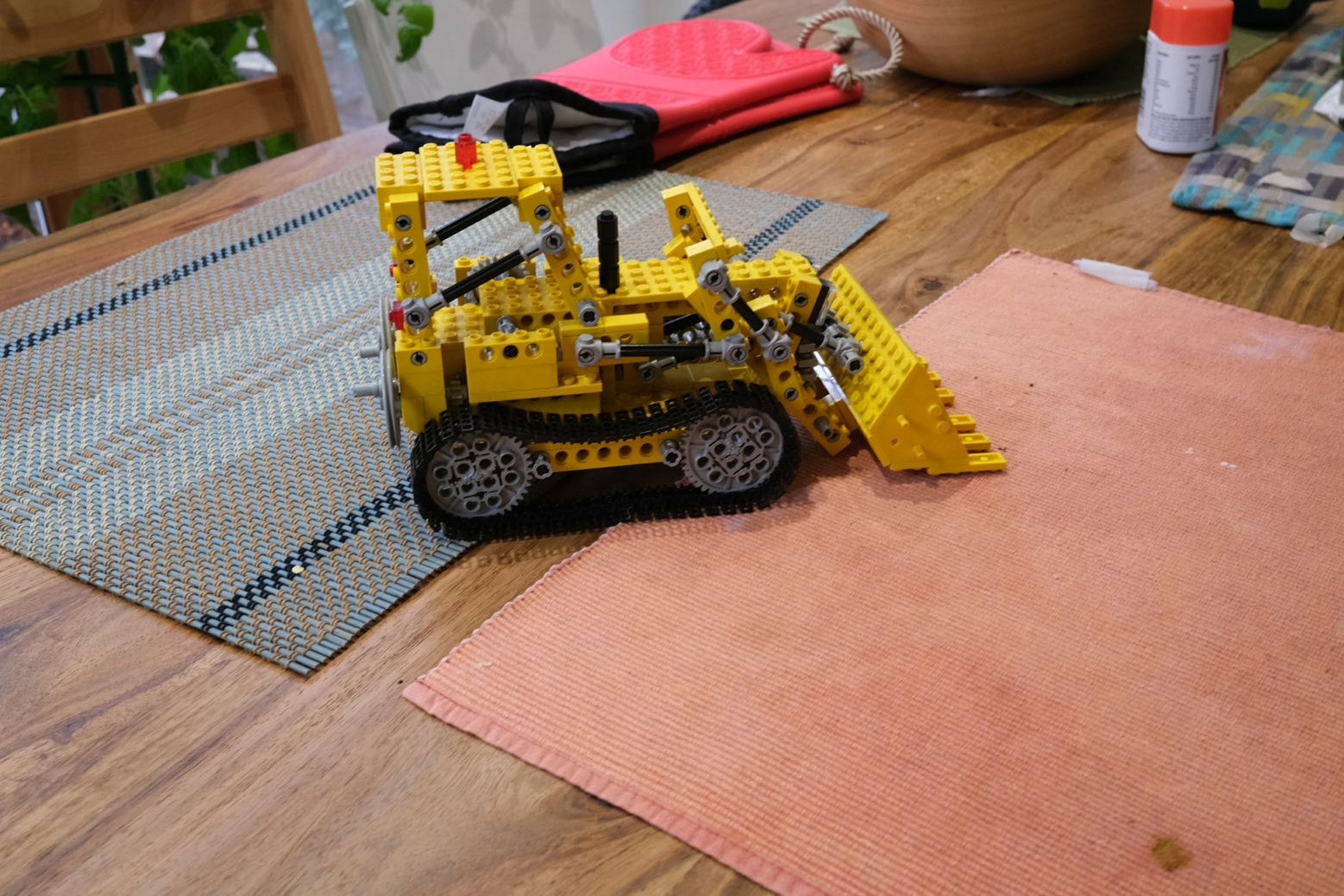}
            \put(66.5,1){
            \setlength{\fboxrule}{1pt} %
            \setlength{\fboxsep}{0pt}  %
            \fcolorbox{SkyBlue}{white}{\includegraphics[width=0.27\textwidth, clip, trim=600px 679px 808px 210px]{fig/DSCF0784.JPG}}
            }
            \put(38.5,43.5){\color{SkyBlue}\linethickness{0.1mm}
            \polygon(0,9.9)(9.9,9.9)(9.9,0)(0,0)
            }
        \end{overpic}
        \label{fig:first}
        \vspace{-4mm}
        \caption{Camera-captured image}
    \end{subfigure}
    \begin{subfigure}[b]{0.32\textwidth}
        \centering
        \label{fig:second}
        \begin{overpic}[width=\textwidth]{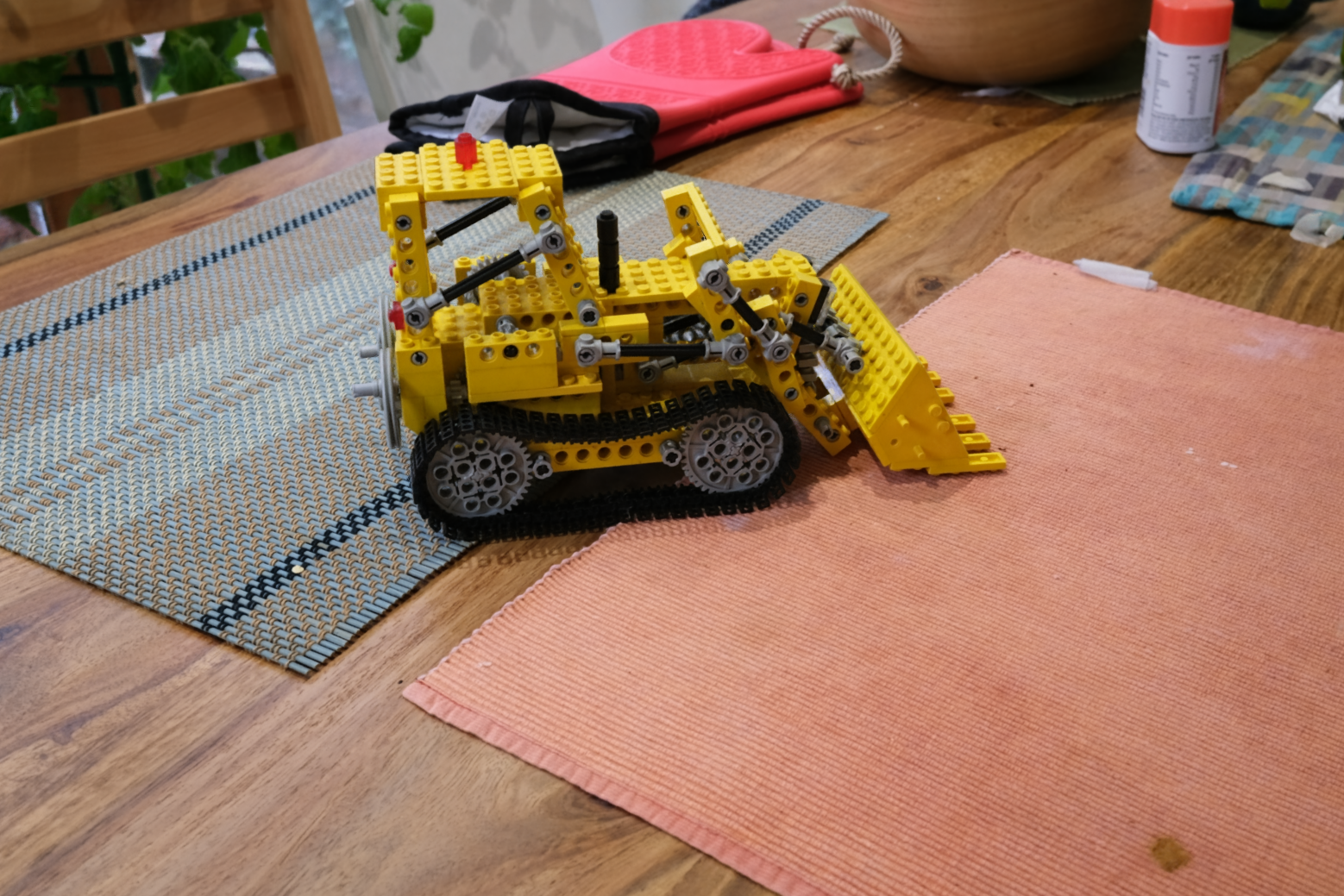}
            \put(66.5,1){
            \setlength{\fboxrule}{1pt} %
            \setlength{\fboxsep}{0pt}  %
            \fcolorbox{SkyBlue}{white}{\includegraphics[width=0.27\textwidth, clip, trim=600px 679px 808px 210px]{fig/color_016.png}}
            }
            \put(38.5,43.5){\color{SkyBlue}\linethickness{0.1mm}
            \polygon(0,9.9)(9.9,9.9)(9.9,0)(0,0)
            }
        \end{overpic}
        \vspace{-4mm}
        \caption{NeRF-rendered image}
    \end{subfigure}
    \begin{subfigure}[b]{0.32\textwidth}
        \centering
        \begin{overpic}[width=\textwidth]{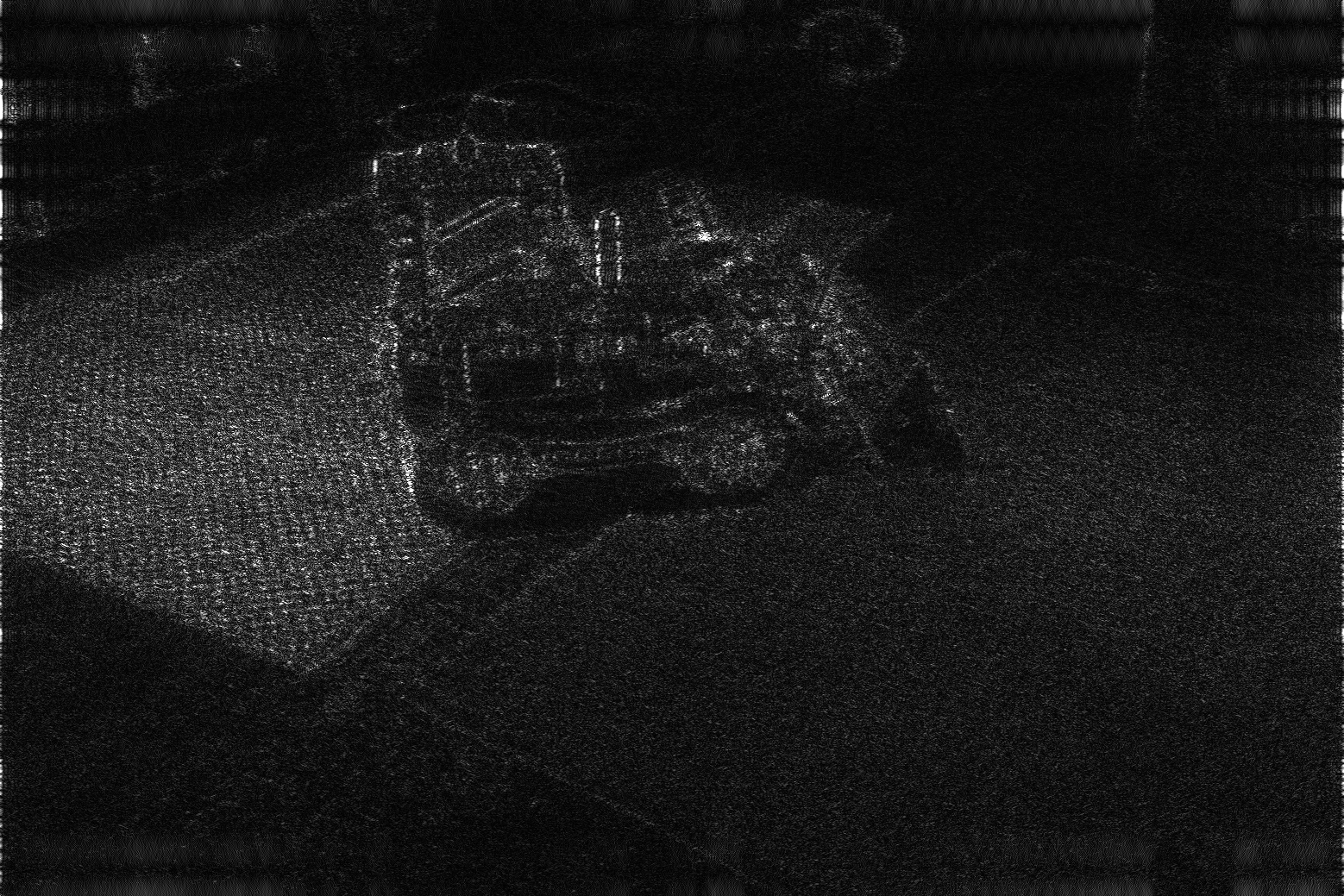}
            \put(66.5,1){
            \setlength{\fboxrule}{1pt} %
            \setlength{\fboxsep}{0pt}  %
            \fcolorbox{SkyBlue}{white}{\includegraphics[width=0.27\textwidth, clip, trim=600px 679px 808px 210px]{fig/kitchen_weight.png}}
            }
            \put(38.5,43.5){\color{SkyBlue}\linethickness{0.1mm}
            \polygon(0,9.9)(9.9,9.9)(9.9,0)(0,0)
            }
        \end{overpic}
        \label{fig:third}
        \vspace{-4mm}
        \caption{Predicted key frequency regions}
    \end{subfigure}
    \vspace{-2mm}
    \caption{\textbf{Spectral deep feature visualization} of ZipNeRF-kitchen samples with high fidelity (35.09 dB in PSNR). (a) A camera-captured image, (b) photorealistic NeRF-rendering, and (c) the key frequency regions (converted into RGB domain after thresholding of predicted feature importance values) are shown. Our classifier not only correctly identified this example as synthetic but also achieved 94\% (cross-method) and 97\% (cross-scene) average accuracy on these high-fidelity renderings. Fine details are visible when zoomed in.}
    \vspace{-2mm}
    \label{fig:zip_kitchen}
\end{figure*}

\noindent\textbf{Rendering quality.}
We introduce a challenging dataset of high-quality NeRF-rendered images that are difficult even for humans to distinguish from real photographs, as depicted in \cref{fig:zip_kitchen} and \cref{fig:more_samples}.
By incorporating samples with enhanced rendering quality, we aim to establish an effective dataset that not only detects NeRF/3DGS renderings but also NeRF/3DGS-manipulated images.
In essence, we utilize test viewpoint renderings to serve as an upper bound for NeRF/3DGS-generated images.
Generally, training and test viewpoints are on the same camera trajectories; rendering from these reliable viewpoints shows better image quality than images rendered from entirely new viewpoints~\cite{f2nerf}.
Additionally, only natural images captured with cameras were considered for the entire dataset, excluding synthetic images, as our aim is to detect where synthesized content might be falsely presented as authentic photography.

\noindent\textbf{Dataset composition.}
3D neural rendering models typically require multiple overlapped images from diverse viewpoints of a single scene for training, which is difficult to obtain through large-scale web crawling.
Thus, we utilized existing datasets for 3D scenes, following their standard training-to-test split detailed in the supplement.
All training and test images for the scenes represent ``real" in our dataset.
After training the scenes, images generated from test viewpoints are considered ``rendered".

\noindent\textbf{Scene diversity.}
To enhance dataset diversity, we prioritized including a variety of scenes over generating numerous samples from a single scene.
We individually trained 72 and 12 distinct scenes for 3D-Rends and 3D-Fakes, respectively, each optimized separately.
Per-method training times are provided in the supplement.

\subsection{Real Imagery and NeRF/3DGS Renderings}
For 3D-Rends, we collect camera-captured object and face scenes from LLFF~\cite{llff}, Mip 360~\cite{mipnerf360}, Faces~\cite{nerface}, and Politicians~\cite{insta}, and use their standard training-to-test splits. We treat the camera-captured images as real imagery and render the corresponding test viewpoints using a diverse set of NeRF/3DGS-based models, including NeRF~\cite{nerf}, Mip-NeRF 360~\cite{mipnerf360}, Instant-NGP~\cite{ingp}, DVGO~\cite{dvgo}, Zip-NeRF~\cite{zipnerf}, NeRFace~\cite{nerface}, AD-NeRF~\cite{adnerf}, INSTA~\cite{insta}, and SplattingAvatar~\cite{splattingavatar}. Thus, our dataset covers both object-centric and facial scenes, as well as diverse rendering pipelines, representations, and resolutions.

\subsection{3D-Renderings and 3D-Edits}
\label{sec:3dfakes}
To benchmark rendered-vs-edited detection, we cover three editing categories that mirror realistic misuse. For every category we include both NeRF and 3DGS methods:
\begin{itemize}
\item \textbf{Object removal:} SPIn-NeRF~\cite{spinnerf} for NeRF and GaussianEditor~\cite{gaussianeditor} for 3DGS, which erase a target object and inpaint the exposed region.
\item \textbf{Prompt-based editing:} Instruct-NeRF2NeRF~\cite{in2n} for NeRF and Instruct-GS2GS~\cite{igs2gs} for 3DGS, which iteratively edit a reconstructed scene from a text instruction.
\item \textbf{Face swap:} INSTA~\cite{insta} for NeRF and SplattingAvatar~\cite{splattingavatar} for 3DGS, which transfer a source subject's expressions onto a target identity.
\end{itemize}
We render the manipulated views and treat them as ``edited'', paired against the corresponding ``unmodified-rendered'' images of the same scene/method. Image counts are reported in the supplement.

\section{Experiments}
\label{sec:experiments}

\subsection{Implementation Details}
We implemented our detector in PyTorch with two encoder layers ($L=2$), spectral distributions of length 100 ($T=100$), batch size 512, and feature dimension $d=64$. The shallow Transformer requires only 147K parameters, scaling linearly with length $T$ and being far more efficient than ResNet-50~\cite{resnet} (25.5M) and ViT-L~\cite{vit} (307M). Training ran for 100 epochs using RAdam optimizer~\cite{radam} with a learning rate of 0.001. We applied frequency augmentation (jitter, scaling, window slicing) with 50\% probability each, and used Pyraformer~\cite{pyraformer} attention blocks with window size [4, 4] and output dimension $D=192$. Both NeRF and 3DGS methods followed hyperparameters from their original papers to ensure high-quality renderings. All models were trained on a single NVIDIA GeForce RTX 4080.

\subsection{Evaluation Setup and Baselines}
\subsubsection{Evaluation Settings}
Classification performance on both datasets can be evaluated using two protocols: cross-method (unknown method) and cross-scene (known method).
A conceptual overview is provided in \cref{fig:nerfakes_protocol}, with a detailed description given below.
Motivated by evaluation settings on GANs~\cite{autogan, log}, we conduct a leave-one-scene-out evaluation for both cross-method and cross-scene settings.
For both settings, we report balanced accuracy (\ie, average of accuracies on real and synthesized imagery) and average precision.

\begin{figure}[t!]
    \centering
    \includegraphics[width=\linewidth,trim={0cm 11.3cm 15cm 2cm}, clip]{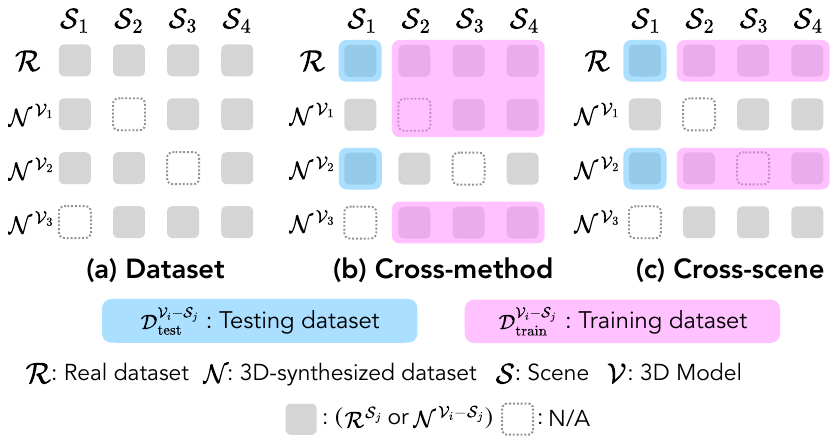}
    \caption{Conceptual illustration of cross-method and cross-scene evaluation settings for synthesized images from scene $\mathcal{S}_{1}$ rendered by 3D neural rendering model $\mathcal{V}_2$ (\ie $\mathcal{N}^{\mathcal{V}_2\text{-}\mathcal{S}_1}$).}
    \label{fig:nerfakes_protocol}
    \vspace{-2mm}
\end{figure}

\subsubsection{Notation}
We denote the two classes as $\mathcal{R}$ and $\mathcal{N}$ in a task-dependent manner: $\mathcal{R}$ refers to real images in real-vs-rendered detection and unmodified rendered images in rendered-vs-edited detection, while $\mathcal{N}$ refers to 3D-rendered images and 3D-edited images, respectively.
As shown in \cref{fig:nerfakes_protocol}, we use $\mathcal{S}_j$ to represent the $j$-th scene and $\mathcal{V}_i$ to denote the $i$-th NeRF/3DGS variant.
The symbol $\mathcal{R}^{\mathcal{S}_j}$ refers to $\mathcal{R}$-class images from the $j$-th scene, while $\mathcal{N}^{\mathcal{V}_i\text{-}\mathcal{S}_j}$ represents $\mathcal{N}$-class images generated by the $i$-th NeRF/3DGS variant for the $j$-th scene.
The symbol $\setminus$ represents set difference.

\subsubsection{Cross-method Evaluation}
To evaluate accuracy on the $j$-th scene of the \textit{unknown} $i$-th NeRF/3DGS-variant $\mathcal{N}^{\mathcal{V}_i\text{-}\mathcal{S}_j}$, we construct test and training sets for a classifier as:
\(\mathcal{D}_{\text{test}}^{\mathcal{V}_i\text{-}\mathcal{S}_j} = \{\mathcal{R}^{\mathcal{S}_j}\cup {\mathcal{N}^{\mathcal{V}_i\text{-}\mathcal{S}_j}}\}\) and
\(\mathcal{D}_{\text{train}}^{\mathcal{V}_i\text{-}\mathcal{S}_j} = \{(\mathcal{R}\setminus\mathcal{R}^{\mathcal{S}_j})\cup {(\mathcal{N}\setminus\mathcal{N}^{\mathcal{V}_i}})\}\).
For example, to evaluate `NeRF-fern' images, the test and training sets are defined as
$\mathcal{D}^{\text{NeRF-fern}}_{\text{test}}=\{\mathcal{R}^{\text{fern}}\cup \mathcal{N}^{\text{NeRF-fern}}\}$ and $\mathcal{D}^{\text{NeRF-fern}}_{\text{train}}=\{(\mathcal{R}\setminus\mathcal{R}^{\text{fern}})\cup (\mathcal{N}\setminus \mathcal{N}^{\text{NeRF}})\}$.

\subsubsection{Cross-scene Evaluation}
To assess accuracy on the $j$-th scene of the \textit{known} $i$-th NeRF/3DGS variant $\mathcal{N}^{\mathcal{V}_i\text{-}\mathcal{S}_j}$, we define test and training sets as \(\mathcal{D}_{\text{test}}^{\mathcal{V}_i\text{-}\mathcal{S}_j} = \{\mathcal{R}^{\mathcal{S}_j} \cup {\mathcal{N}^{\mathcal{V}_i\text{-}\mathcal{S}_j}}\}\) and
\(\mathcal{D}_{\text{train}}^{\mathcal{V}_i\text{-}\mathcal{S}_j} = \{(\mathcal{R}\setminus\mathcal{R}^{\mathcal{S}_j})\cup (\mathcal{N}^{\mathcal{V}_i}\setminus\mathcal{N}^{\mathcal{V}_i\text{-}\mathcal{S}_j})\}\).
For instance, to evaluate `NeRF-fern' images, the test and training sets are constructed as
$\mathcal{D}^{\text{NeRF-fern}}_{\text{test}}=\{\mathcal{R}^{\text{fern}}\cup \mathcal{N}^{\text{NeRF-fern}}\}$ and
$\mathcal{D}^{\text{NeRF-fern}}_{\text{train}}=\{(\mathcal{R}\setminus\mathcal{R}^{\text{fern}})\cup (\mathcal{N}^{\text{NeRF}}\setminus \mathcal{N}^{\text{NeRF-fern}})\}$.

\begin{table*}[t!]
\centering
\resizebox{0.9\linewidth}{!}{
\begin{tabular}{lccccccccccc|c}
\toprule
& Type & Metrics & NeRF & \makecell{Instant-\\NGP} & \makecell{Mip-NeRF\\360} & DVGO & Zip-NeRF & NeRFace & AD-NeRF & INSTA & \makecell{Splatting-\\Avatar} & Avg. \\
\midrule
\multirow{2}{*}{Dzanic \etal~\cite{deepgen}} & \multirow{2}{*}{freq.} & Acc & 59.44 & 50.97 & 71.72 & 40.30 & 66.86 & 82.70 & 47.27 & 80.23 & 62.55 & 62.45 \\
& & AP & 31.66 & 23.45 & 40.84 & 12.97 & 29.80 & 84.38 & 36.00 & 85.78 & 66.73 & 45.73 \\
\midrule
\multirow{2}{*}{Durall \etal~\cite{upconv}} & \multirow{2}{*}{freq.} & Acc & 73.97 & 66.07 & 84.10 & 40.93 & 71.90 & 87.75 & 82.53 & 85.78 & 85.54 & 75.40 \\
& & AP & 76.18 & 65.03 & 83.24 & 35.69 & 84.95 & 99.43 & 73.87 & 99.80 & 99.99 & 79.80 \\
\midrule
\multirow{2}{*}{ResNet-50~\cite{resnet}} & \multirow{2}{*}{image} & Acc & 75.21 & 76.91 & 76.84 & 74.95 & 76.37 & 73.52 & 70.19 & 74.26 & 72.75 & 74.55 \\
& & AP & 82.19 & 84.15 & 84.39 & 83.29 & 84.31 & 80.75 & 77.70 & 79.77 & 77.44 & 81.55 \\
\midrule
\multirow{2}{*}{Ojha \etal~\cite{unidet}} & \multirow{2}{*}{image} & Acc & 73.47 & 75.41 & 76.63 & 73.51 & 74.91 & 75.96 & 72.50 & 74.18 & 71.85 & 74.27 \\
& & AP & 82.85 & 85.43 & 85.41 & 83.64 & 85.48 & 84.60 & 82.16 & 78.98 & 76.26 & 82.76 \\
\midrule
\multirow{2}{*}{Ours} & \multirow{2}{*}{freq.} & \cellcolor{lightgray}Acc & \cellcolor{lightgray}96.90 & \cellcolor{lightgray}91.58 & \cellcolor{lightgray}92.35 & \cellcolor{lightgray}96.52 & \cellcolor{lightgray}84.47 & \cellcolor{lightgray}95.44 & \cellcolor{lightgray}98.28 & \cellcolor{lightgray}100 & \cellcolor{lightgray}100 & \cellcolor{lightgray}\textbf{95.06} \\
 & & \cellcolor{lightgray}AP & \cellcolor{lightgray}98.79 & \cellcolor{lightgray}89.92 & \cellcolor{lightgray}82.57 & \cellcolor{lightgray}97.95 & \cellcolor{lightgray}67.17 & \cellcolor{lightgray}99.35 & \cellcolor{lightgray}100 & \cellcolor{lightgray}100 & \cellcolor{lightgray}100 & \cellcolor{lightgray}\textbf{92.86} \\
\bottomrule
\end{tabular}
}
\caption{Real-vs-rendered classification comparison with baseline methods on \textbf{cross-method evaluation}. All results are averaged across \textit{unseen} scenes in a leave-one-scene-out configuration, with the best results in \textbf{bold}. All models are trained on the \underline{3D-Rends} dataset.}
\label{tab:cross_method_comparison}
\end{table*}

\begin{table*}[t!]
\centering
\resizebox{0.9\linewidth}{!}{
\begin{tabular}{lccccccccccc|c}
\toprule
& Type & Metrics & NeRF & \makecell{Instant-\\NGP} & \makecell{Mip-NeRF\\360} & DVGO & Zip-NeRF & NeRFace & AD-NeRF & INSTA & \makecell{Splatting-\\Avatar} & Avg. \\
\midrule
\multirow{2}{*}{Dzanic~\etal~\cite{deepgen}} & \multirow{2}{*}{freq.} & Acc & 71.70 & 71.82 & 64.07 & 57.38 & 62.70 & 97.14 & 61.78 & 95.39 & 100 & 75.78 \\
& & AP & 56.97 & 59.79 & 54.73 & 24.89 & 42.57 & 98.28 & 51.84 & 97.18 & 100 & 65.14 \\
\midrule
\multirow{2}{*}{Durall~\etal~\cite{upconv}} & \multirow{2}{*}{freq.} & Acc & 84.99 & 80.51 & 85.70 & 80.41 & 98.12 & 88.60 & 83.27 & 97.22 & 100 & 88.76 \\
& & AP & 87.13 & 82.38 & 91.94 & 71.20 & 99.26 & 90.92 & 99.89 & 100 & 100 & 91.41 \\
\midrule
\multirow{2}{*}{ResNet-50~\cite{resnet}} & \multirow{2}{*}{image} & Acc & 50.30 & 50.28 & 50.14 & 52.16 & 50.46 & 55.78 & 52.39 & 61.65 & 62.48 & 53.96 \\
& & AP & 19.04 & 18.41 & 17.97 & 15.09 & 13.51 & 54.01 & 57.12 & 66.54 & 61.26 & 35.88 \\
\midrule
\multirow{2}{*}{Ojha~\etal~\cite{unidet}} & \multirow{2}{*}{image} & Acc & 51.97 & 53.19 & 52.44 & 50.74 & 52.53 & 52.01 & 58.99 & 52.60 & 62.34 & 54.09 \\
& & AP & 16.05 & 15.73 & 16.28 & 18.57 & 16.04 & 44.34 & 43.66 & 59.78 & 73.17 & 33.74 \\
\midrule
\multirow{2}{*}{Ours} & \multirow{2}{*}{freq.} & \cellcolor{lightgray}Acc & \cellcolor{lightgray}84.66 & \cellcolor{lightgray}77.67 & \cellcolor{lightgray}83.53 & \cellcolor{lightgray}99.43 & \cellcolor{lightgray}89.86 & \cellcolor{lightgray}88.50 & \cellcolor{lightgray}100 & \cellcolor{lightgray}100 & \cellcolor{lightgray}100 & \cellcolor{lightgray}\textbf{91.52} \\
& & \cellcolor{lightgray}AP & \cellcolor{lightgray}86.37 & \cellcolor{lightgray}61.16 & \cellcolor{lightgray}92.82 & \cellcolor{lightgray}96.60 & \cellcolor{lightgray}96.09 & \cellcolor{lightgray}100 & \cellcolor{lightgray}100 & \cellcolor{lightgray}100 & \cellcolor{lightgray}100 & \cellcolor{lightgray}\textbf{92.56} \\
\bottomrule
\end{tabular}
}
\caption{Real-vs-rendered classification comparison with baseline methods for \textbf{cross-scene evaluation}. All results are averaged across \textit{unseen} scenes in a leave-one-scene-out configuration, with the best results in \textbf{bold}. All models are trained on the \underline{3D-Rends} dataset.}
\label{tab:cross_scene_comparison}
\end{table*}

\subsubsection{Evaluation Baselines}
We compared our method with spectral distribution-based and pre-trained image model-based forgery detectors.

\noindent\textbf{Spectral distribution methods.}
We include spectral distributions-based detectors, which reached over 90\% accuracy on GAN forgeries.
(i) Dzanic~\etal~\cite{deepgen} normalized one-dimensional frequency by the first amplitude element and used SVM~\cite{svm} for classification.
(ii) Durall~\etal~\cite{upconv} normalized the spectra by the value of threshold wavenumber 75 and used two decay parameters fitting the power law~\cite{powerlaw} decay function, with KNN~\cite{knn} ($k=5$) for classification.

\noindent\textbf{Image model methods.}
We compared the image-based models using deep features: (iii) ResNet-50~\cite{resnet} pretrained on ImageNet~\cite{imagenet} or (iv) Ojha~\etal~\cite{unidet} (ViT~\cite{vit} pretrained on CLIP~\cite{clip}) by fine-tuning both classifiers on each dataset.
Frozen encoder features are known to increase generalizability in detecting synthetic methods, particularly for unknown forgeries, as discussed in \cite{unidet, clipdet}.

\begin{table}[t!]
\centering
\resizebox{0.99\linewidth}{!}{
\begin{tabular}{lcccccccc}
\toprule
\multirow{2}{*}{}
& \multirow{2}{*}{Metrics}
& \multicolumn{2}{c}{\makecell{Object-removal}}
& \multicolumn{2}{c}{\makecell{Instruction-edit}}
& \multicolumn{2}{c}{\makecell{Face-swap}}
& \multirow{2}{*}{Avg.} \\
\cmidrule(lr){3-4}
\cmidrule(lr){5-6}
\cmidrule(lr){7-8}
&
& NeRF & 3DGS
& NeRF & 3DGS
& NeRF & 3DGS
& \\
\midrule
\multirow{2}{*}{Dzanic \etal~\cite{deepgen}}
& Acc & 50.00 & 41.53 & 68.33 & 64.10 & 75.00 & 98.57 & 66.26 \\
& AP  & 32.05 & 68.08 & 87.33 & 93.50 & 93.37 & 99.99 & 79.05 \\
\midrule
\multirow{2}{*}{Durall \etal~\cite{upconv}}
& Acc & 50.00 & 45.97 & 49.62 & 38.21 & 73.11 & 90.68 & 57.93 \\
& AP  & 50.00 & 50.00 & 80.66 & 72.61 & 86.60 & 94.57 & 72.41 \\
\midrule
\multirow{2}{*}{ResNet-50~\cite{resnet}}
& Acc & 55.20 & 55.50 & 68.88 & 54.02 & 84.64 & 83.72 & 66.99 \\
& AP  & 38.82 & 48.33 & 91.89 & 75.94 & 95.41 & 90.48 & 73.48 \\
\midrule
\multirow{2}{*}{Ojha \etal~\cite{unidet}}
& Acc & 68.95 & 49.09 & 78.28 & 51.26 & 81.64 & 49.93 & 63.19 \\
& AP  & 66.34 & 65.46 & 96.26 & 81.74 & 93.29 & 76.87 & 79.99 \\
\midrule
\multirow{2}{*}{Ours}
& \cellcolor{lightgray}Acc & \cellcolor{lightgray}87.71 & \cellcolor{lightgray}100.00 & \cellcolor{lightgray}94.84 & \cellcolor{lightgray}88.18 & \cellcolor{lightgray}85.04 & \cellcolor{lightgray}97.82 & \cellcolor{lightgray}\textbf{92.26} \\
& \cellcolor{lightgray}AP & \cellcolor{lightgray}98.05 & \cellcolor{lightgray}100.00 & \cellcolor{lightgray}99.56 & \cellcolor{lightgray}96.06 & \cellcolor{lightgray}95.64 & \cellcolor{lightgray}98.93 & \cellcolor{lightgray}\textbf{98.04} \\
\bottomrule
\end{tabular}
}
\caption{Rendered-vs-edited classification comparison with baseline methods for \textbf{cross-scene} evaluation. The best results are shown in \textbf{bold}. All models are trained on the \underline{3D-Fakes} dataset.}
\label{tab:manip_results}
\end{table}

\begin{figure}[t!]
\centering
\includegraphics[width=0.99\linewidth]{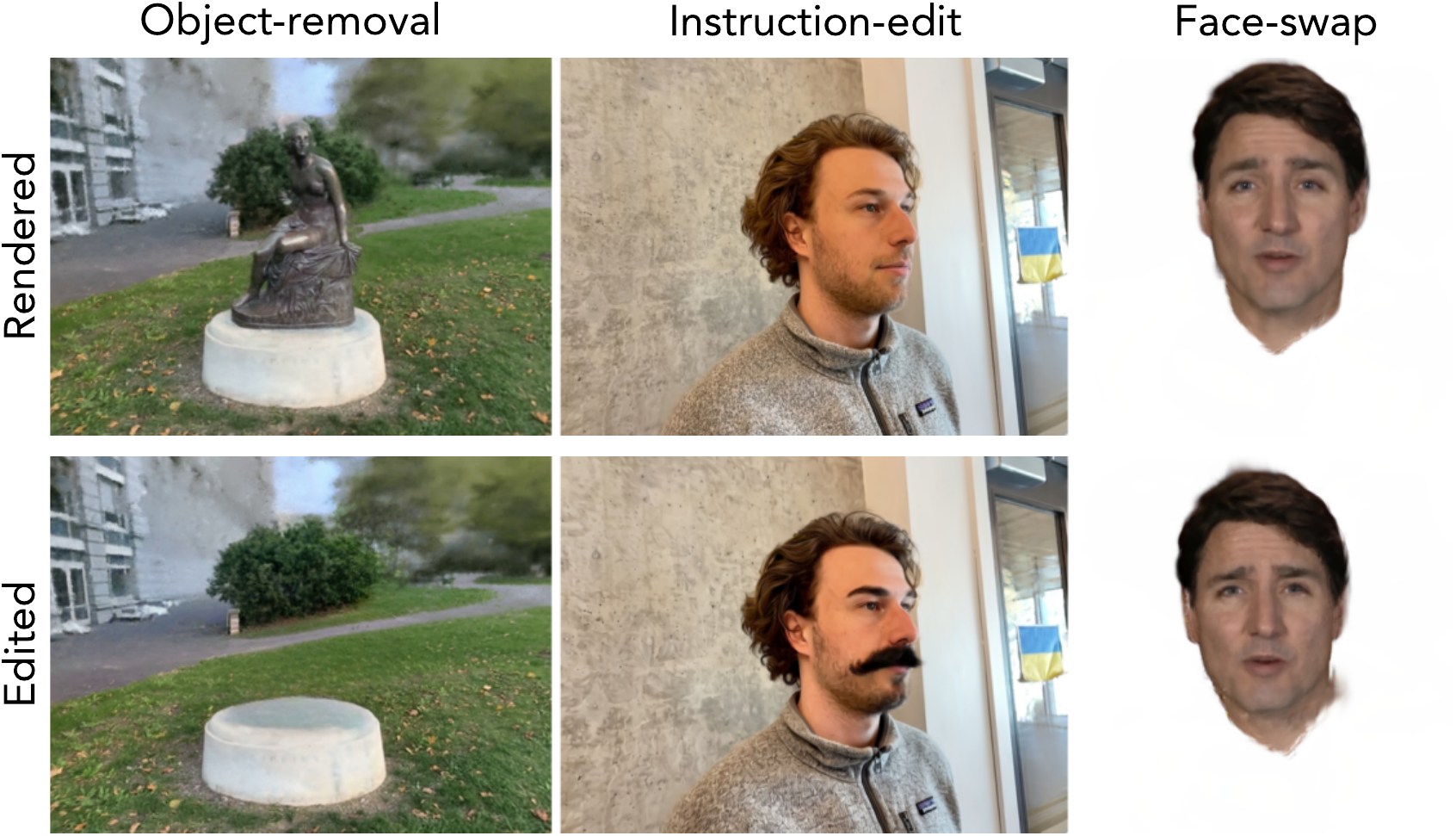}
\caption{Rendered-vs-edited examples from \underline{3D-Fakes} across three manipulation types. Left: object removal~\cite{spinnerf}; middle: instruction-guided editing~\cite{igs2gs}; right: cross-identity face swap (biden $\to$ justin) ~\cite{splattingavatar}.}
\label{fig:manip_qual}
\end{figure}

\subsection{Detection Results}
\label{sec:results}
\noindent\textbf{Cross-method evaluation.}
\cref{tab:cross_method_comparison} compares the cross-method detection performance with our baselines.
Overall, our detector surpasses both image and frequency baselines by 19\% in average accuracy.
Note that it performs exceptionally well on the facial datasets such as NeRFace, AD-NeRF, INSTA and SplattingAvatar, which are particularly susceptible to digital impersonation.
This is because spectral discrepancies of facial scenes are more diverse than natural scenes, resulting from cropping and matting required for generating facial avatars.
3D-Forensics effectively captures this variability, whereas baseline methods do not.

\noindent\textbf{Cross-scene evaluation.}
\cref{tab:cross_scene_comparison} presents detection performance for unknown scenes, given samples from a known method.
This setting evaluates the ability to capture forgery features within a variant using fewer samples than cross-method evaluation.
3D-Forensics outperforms the baselines by effectively capturing spectral features of specific 3D model variants, enabling detection of new samples from the same variant with a mean accuracy of 91.52\%.

\noindent\textbf{Rendered-vs-edited evaluation.}
We evaluate 3D-Forensics on 3D-Fakes, which covers object removal, instruction-based editing, and cross-identity face swap. For both NeRF- and 3DGS-based methods, the detector distinguishes unmodified renders from their edited counterparts. As shown in \cref{tab:manip_results}, 3D-Forensics achieves the best average performance under cross-scene evaluation with 92.26\% accuracy, outperforming the strongest baseline by 25.27\%. Evaluation details are provided in the supplement.

\noindent\textbf{Universal detection.}
State-of-the-art universal forgery detectors~\cite{cnndet, unidet, code} have demonstrated generalizability in correctly identifying images from unseen generative models as synthetic. However, \cref{tab:universal} reveals that they underperform on 3D-Rends, indicating that 3D-generated images possess distinct characteristics compared to those from CNNs, GANs, or DMs. By introducing 3D-Rends as a new family of synthetic images, we present a novel challenge for the research community and promote more robust detection methods for all types of network-generated images.

\begin{table}[t!]
\centering
\resizebox{0.85\linewidth}{!}{
\begin{tabular}{cccc}
\toprule
Metrics & Wang~\etal~\cite{cnndet} & Ojha~\etal~\cite{unidet} & Tan~\etal~\cite{npr}\\
\midrule
Acc & 51.84 & 71.20 & 67.27 \\
AP & 66.95 & 83.62 & 56.74 \\
\bottomrule
\end{tabular}
}
\caption{Detection performance of state-of-the-art universal forgery detectors on the 3D-Rends dataset.}
\label{tab:universal}
\vspace{-2mm}
\end{table}

\subsection{Analysis}
\label{sec:analysis}
\noindent\textbf{Limitations of the baselines.}
A comparison between the results of cross-method and cross-scene evaluations reveals the limitations of the baseline methods:
(i) Frequency-based baseline models demonstrate strength in capturing spectral discrepancies but lack generalizability, resulting in lower performance in cross-method comparison due to their limited representation capability.
(ii) Image-based models perform well on unknown methods with 5k images; however, their effectiveness declines significantly in cross-scene evaluations because they overfit on a limited number of training samples.
In contrast, 3D-Forensics demonstrates robust performance across both cross-method and cross-scene evaluations, thanks to its deep spectral distributions.

\begin{figure}[t!]
  \centering
    \includegraphics[width=0.85\linewidth, trim={0.1cm 0.2cm 0.2cm 0cm}, clip]{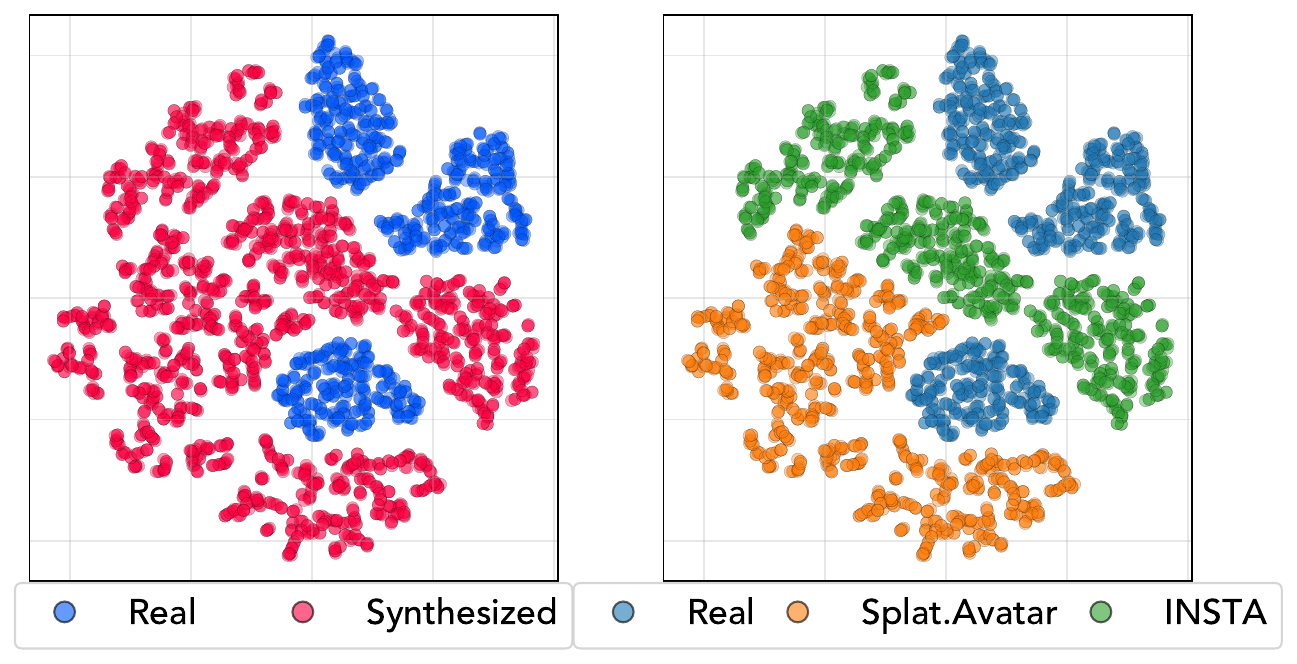}
   \caption{T-SNE visualization of all the Politicians scenes, marked by binary labels (left) and method labels (right).}
   \label{fig:tsne}
   \vspace{-2mm}
\end{figure}

\noindent\textbf{Feature visualization.}
The embedding space obtained from spectral deep features forms distinguishable clusters of real and NeRF/3DGS-rendered samples, as shown in \cref{fig:tsne} (left). Furthermore, although the classifier was trained to separate real and synthetic images, the learned embeddings naturally group samples according to their corresponding 3D methods, as illustrated in the right figure.

\begin{figure}[t!]
  \centering
    \includegraphics[width=0.95\linewidth, trim={0.1cm 0cm 0.2cm 0cm}, clip]{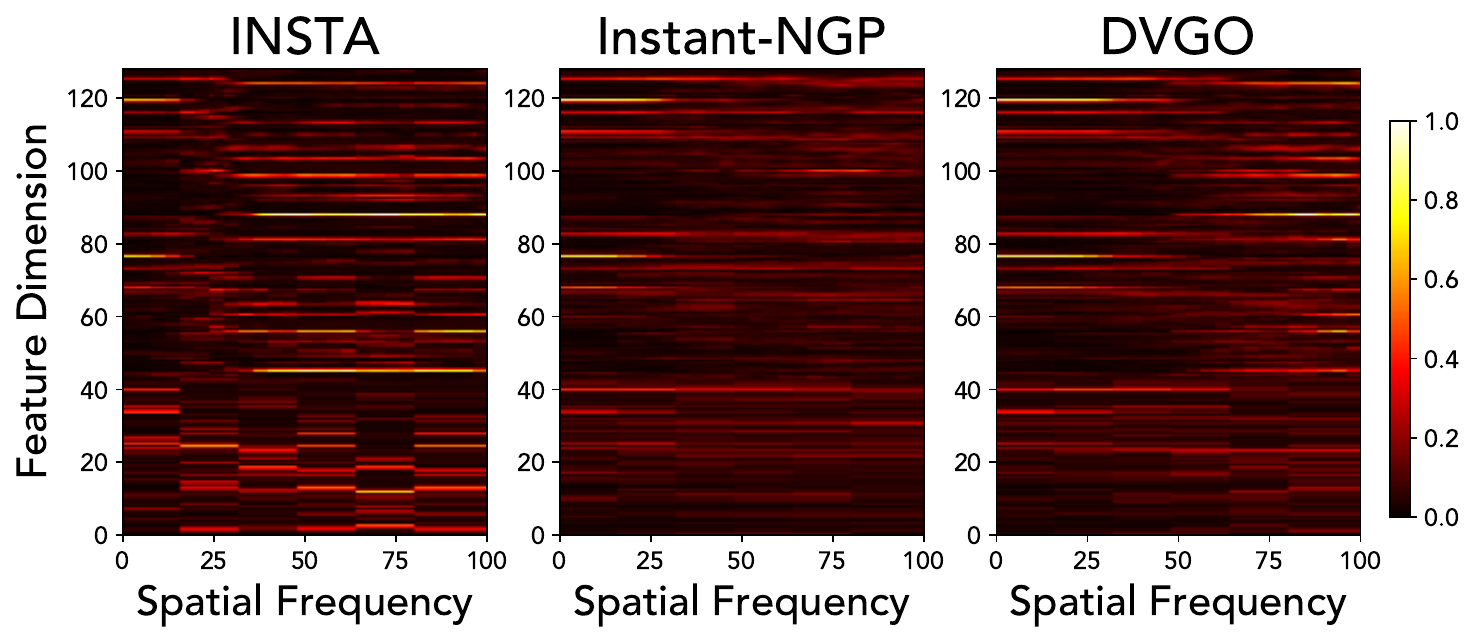}
   \caption{Feature importance visualization for multiple methods.}
   \label{fig:feature}
   \vspace{-1mm}
\end{figure}

\cref{fig:feature} visualizes feature importance for different 3D models.
Here, feature importance denotes an average of absolute values of spectral features to indicate each feature's influence on the classifier.
The results demonstrate that our classifier adapts its focus to different spectral ranges and weights, effectively capturing the variable and broad spectral discrepancies of 3D-synthesized images discussed in~\cref{subsec:nerf_traces}.

\noindent\textbf{Ablation study.}
\cref{tab:ablation} shows additional cross-method evaluations with various attention blocks, including those from the vanilla Transformer~\cite{transformer}, TimesNet~\cite{timesnet}, and PyraFormer~\cite{pyraformer}, indicating that lightweight Transformer architectures perform well; pyramidal attention blocks with multi-scale windows achieve the best results.

\begin{table}[t!]
\centering
\resizebox{0.85\linewidth}{!}{
\begin{tabular}{cccc}
\toprule
 Metrics & Vanilla~\cite{transformer} & TimesNet~\cite{timesnet} & PyraFormer~\cite{pyraformer} \\
\midrule
Acc & 88.43 & 92.55 & 95.06 \\
AP & 88.70 & 90.47 & 92.86 \\
\bottomrule
\end{tabular}
}
\caption{Performance comparison using different attention blocks.}
\label{tab:ablation}
\vspace{-3mm}
\end{table}

\section{Conclusion}

We proposed 3D-Forensics, a simple yet effective framework that learns compact spectral distributions for detecting photorealistic NeRF/3DGS-synthesized images. Using our 3D-Rends and 3D-Fakes datasets, we show that spectral cues distinguish camera-captured images from renderings with 95.06\% accuracy and further detect NeRF/3DGS-based edits with 92.26\% accuracy. These results demonstrate our approach's effectiveness in identifying potential misuse of photorealistic NeRF-based synthesis.

{
    \small
    \bibliographystyle{ieeenat_fullname}
    \bibliography{main}
}
\clearpage
\maketitlesupplementary

\setcounter{section}{0}
\renewcommand{\thesection}{\Alph{section}}

\renewcommand{\theHsection}{supp.\thesection}
\renewcommand{\theHsubsection}{supp.\thesubsection}

\noindent{\large\bfseries Table of Contents}\quad
\leaders\hrule height 0.5ex depth -0.46ex\hfill\kern0pt
\startcontents[suppl]
\printcontents[suppl]{}{1}{\setcounter{tocdepth}{2}}
\noindent\rule{\linewidth}{0.4pt}
\vspace{0.5em}

In the following, we first detail the construction of the proposed 3D-Rends and 3D-Fakes datasets in \cref{sec:details_datasets}, and then provide the corresponding implementation details and computational costs, including a quantitative assessment of rendering fidelity, in \cref{sec:impl_details}.
\cref{sec:addexp} presents per-scene results on 3D-Rends and on 3D-Fakes, additional NeRF/3DGS-rendered examples, further spectral distributions, robustness to image transformations, and state-of-the-art universal forgery detection on the 3D-Rends dataset.
Finally, we discuss the limitations and societal impacts of our work in \cref{sec:limitations}.

\section{Details on the Datasets}
\label{sec:details_datasets}

\subsection{Composition and Sampling}
The detailed composition of the benchmark is summarized in~\cref{tab:detailed_dataset_composition}. For LLFF and Mip-NeRF 360, we follow a 7:1 training/test split, producing different numbers of held-out real and rendered images depending on the scene. For the face-centric datasets, Faces provides approximately 5,000 training frames and 1,000 test frames per subject, while Politicians provides approximately 2,000 training frames and 350 test frames per subject. We uniformly sample frames from these splits to construct the final benchmark. Overall, \textbf{3D-Rends} contains 3,748 real images and 4,176 NeRF/3DGS-rendered images. \textbf{3D-Fakes} contains paired 3D-rendered and 3D-edited images across object-removal, prompt-based editing, and face-swap tasks, resulting in 2,079 unedited renderings and 4,123 edited images.

\subsection{Construction of 3D-Rends}
We construct 3D-Rends from four camera-captured source datasets. LLFF~\cite{llff} contains forward-facing scenes with limited camera motion, while Mip-NeRF 360~\cite{mipnerf360} provides challenging 360-degree captures of complex and unbounded scenes. Faces~\cite{nerface} contains conversational facial videos, and Politicians~\cite{insta} includes talking-head videos collected from YouTube. For each source dataset, we follow the standard train/test split used in the original works. We use the camera-captured test images as real samples ($\mathcal{R}_\text{real}$), and optimize each 3D representation on the corresponding training views to render held-out test viewpoints as synthetic samples ($\mathcal{N}_\text{rend}$). Object and scene renderings are generated using NeRF~\cite{nerf}, Mip-NeRF 360~\cite{mipnerf360}, Instant-NGP~\cite{ingp}, DVGO~\cite{dvgo}, and Zip-NeRF~\cite{zipnerf}, while facial renderings are generated using NeRFace~\cite{nerface}, AD-NeRF~\cite{adnerf}, INSTA~\cite{insta}, and SplattingAvatar~\cite{splattingavatar}.

\subsection{Construction of 3D-Fakes}
\textbf{3D-Fakes} is constructed to evaluate rendered-vs-edited detection under realistic 3D editing scenarios. Our manipulation suite spans three editing categories, each containing one NeRF-based and one 3DGS-based editing pipeline (see~\cref{sec:3dfakes}). For object removal, we erase a target object and inpaint the removed region using SPIn-NeRF~\cite{spinnerf} for NeRF and GaussianEditor~\cite{gaussianeditor} for 3DGS. For prompt-based editing, we apply text-instructed edits using Instruct-NeRF2NeRF~\cite{in2n} for NeRF and Instruct-GS2GS~\cite{igs2gs} for 3DGS. For cross-identity face swap, we transfer expressions from source to target subjects in the Politicians dataset (\eg, obama, justin $\rightarrow$ biden) using INSTA~\cite{insta} for NeRF and SplattingAvatar~\cite{splattingavatar} for 3DGS.

\begin{table*}[t!]
\centering

\begin{subtable}{0.7\linewidth}
\centering
\resizebox{\linewidth}{!}{
\begin{tabular}{llcc}
\toprule
Source Dataset & Scenes & \#Scenes & \#Images \\
\midrule
Faces & person1, person2, person3 & 3 & 882 \\
LLFF & fern, flower, fortress, horns, leaves, orchids, room, trex & 8 & 305 \\
Mip 360 & bicycle, bonsai, counter, garden, kitchen, stump, livingroom & 7 & 1,626 \\
Politicians & biden, justin, obama & 3 & 935 \\
\midrule
\textbf{Total} & -- & \textbf{21} & \textbf{3,748} \\
\bottomrule
\end{tabular}
}
\caption{Real images ($\mathcal{R}_\text{real}$).}
\label{tab:dataset_composition_real}
\end{subtable}

\vspace{0.6em}

\begin{subtable}{0.4\linewidth}
\centering
\resizebox{\linewidth}{!}{
\begin{tabular}{lccc}
\toprule
3D Method & Source Dataset & \#Scenes & \#Images \\
\midrule
AD-NeRF & Faces & 3 & 540 \\
DVGO & LLFF & 8 & 43 \\
Instant-NGP & LLFF + Mip 360 & 15 & 249 \\
INSTA & Politicians & 3 & 1,050 \\
Mip-NeRF 360 & LLFF + Mip 360 & 15 & 249 \\
NeRF & LLFF + Mip 360 & 15 & 249 \\
NeRFace & Faces & 3 & 540 \\
SplattingAvatar & Politicians & 3 & 1,050 \\
Zip-NeRF & Mip 360 & 7 & 206 \\
\midrule
\textbf{Total} & -- & \textbf{72} & \textbf{4,176} \\
\bottomrule
\end{tabular}
}
\caption{NeRF/3DGS-rendered images ($\mathcal{N}_\text{rend}$).}
\label{tab:dataset_composition_nerf_renderings}
\end{subtable}

\vspace{0.6em}

\begin{subtable}{0.7\linewidth}
\centering
\resizebox{\linewidth}{!}{
\begin{tabular}{lllcccc}
\toprule
Manipulation Type & 3D Method & Source Data & \#Scenes & \#Unedited & \#Edited & \#Images \\
\midrule
\multirow{2}{*}{Object-removal}
& SPIn-NeRF & hat, statue & 2 & 240 & 240 & 480 \\
& GaussianEditor & horns, trex & 2 & 117 & 117 & 234 \\
\midrule
\multirow{2}{*}{Instruction-edit}
& Instruct-NeRF2NeRF & face, bear & 2 & 161 & 483 & 644 \\
& Instruct-GS2GS & face, bear & 2 & 161 & 483 & 644 \\
\midrule
\multirow{2}{*}{Face-swap}
& INSTA & biden, justin & 2 & 700 & 1,400 & 2,100 \\
& SplattingAvatar & biden, justin & 2 & 700 & 1,400 & 2,100 \\
\midrule
\textbf{Total} & -- & -- & \textbf{12} & \textbf{2,079} & \textbf{4,123} & \textbf{6,202} \\
\bottomrule
\end{tabular}
}
\caption{3D-rendered and 3D-edited images ($\mathcal{R}_\text{rend}$ and $\mathcal{N}_\text{edit}$).}
\end{subtable}
\caption{Detailed dataset composition. We report detailed statistics of the benchmark, which consists of \textbf{3D-Rends} and \textbf{3D-Fakes}. We report the source datasets, scenes, rendering/editing methods, and the number of images for each subset.}
\label{tab:detailed_dataset_composition}
\end{table*}

\begin{table}[t!]
\centering

\begin{subtable}{0.99\linewidth}
\centering
\resizebox{0.72\linewidth}{!}{
\begin{tabular}{lrr}
    \toprule
    Model & \makecell{Per-scene\\Training Time} & \makecell{\# of\\Scenes} \\
    \midrule
    NeRF & 8 hrs & 15 \\
    Mip-NeRF 360 & 22 hrs & 15 \\
    Instant-NGP & 3 mins & 15 \\
    DVGO & 10 mins & 8 \\
    Zip-NeRF & 5 hrs & 7 \\
    NeRFace & 2 days & 3 \\
    AD-NeRF & 1.3 days & 3 \\
    INSTA & 20 mins & 3 \\
    SplattingAvatar & 25 mins & 3 \\
    \bottomrule
\end{tabular}
}
\caption{Training times for rendering methods used in 3D-Rends.}
\label{tab:gputime_rends}
\end{subtable}

\vspace{0.6em}

\begin{subtable}{0.99\linewidth}
\centering
\resizebox{0.72\linewidth}{!}{
\begin{tabular}{lrr}
    \toprule
    Editing Method & \makecell{Per-edit\\Training Time} & \makecell{\# of\\Edits} \\
    \midrule
    SPIn-NeRF & $\sim$40 mins & 2 \\
    GaussianEditor & $\sim$6 mins & 2 \\
    Instruct-NeRF2NeRF & $\sim$6 hrs & 6 \\
    Instruct-GS2GS & $\sim$35 mins & 6 \\
    \bottomrule
\end{tabular}
}
\caption{Training times for editing methods used in 3D-Fakes. Object-removal methods perform one edit per scene, while prompt-based methods apply three instructions per scene.}
\label{tab:gputime_fakes}
\end{subtable}

\caption{\textbf{Training time statistics.} We report per-scene training times for the rendering methods used in 3D-Rends and per-edit training times for the editing methods used in 3D-Fakes.}
\label{tab:gputime}
\end{table}

\section{Implementation Details for Dataset Construction}
\label{sec:impl_details}

\subsection{Training Configurations}
We selected NeRF/3DGS-based methods that significantly enhance rendering quality or reduce training time, increasing their potential use by adversaries. We follow most of the hyperparameters and configurations provided in the official repositories.

\noindent\textbf{Image resolution and preprocessing.} LLFF~\cite{llff} scenes were rendered with a downsampling factor of 4 applied to the original images. For Mip 360~\cite{mipnerf360} scenes, two downsampling factors were applied, following established conventions~\cite{dvgo, zipnerf}: factor 4 for \texttt{[bicycle, counter, garden, stump]} and factor 2 for \texttt{[bonsai, kitchen, livingroom]}. These settings were consistently applied to all Mip 360 scene renderings in this paper.

\noindent\textbf{NeRF}~\cite{nerf} is a seminal work for constructing 3D scenes and synthesizing novel views, employing both coarse and fine networks. For a total of 500k iterations, we used 1024 random rays per gradient step, 64 coarse and 64 fine samples per ray.

\noindent\textbf{Mip-NeRF 360}~\cite{mipnerf360} extends NeRF to handle unbounded scenes with high levels of detail. We trained the model for 250k iterations using 32 samples for NeRF MLP and 128 samples for Proposal MLP.

\noindent\textbf{Instant-NGP}~\cite{ingp} improves training efficiency and rendering quality by leveraging grid-based representations. For preprocessing, camera parameter data from LLFF formats was converted to Instant-NGP-compatible formats.
The model was trained for 35k iterations with a marching cubes grid resolution of 256.

\noindent\textbf{DVGO}~\cite{dvgo} enhances training time and rendering fidelity using voxel grid representations. LLFF scenes are trained for 30k iterations, and Mip 360 scenes are optimized for 40k iterations. For both settings, 4096 random rays per optimization step are used.

\noindent\textbf{Zip-NeRF}~\cite{zipnerf} combines grid-based representations and scale-aware sampling and achieves anti-aliased and efficient renderings. Each scene was optimized over 200k training iterations.

\noindent\textbf{NeRFace}~\cite{nerface} is the first NeRF-based model applied to facial applications. For 400k iterations, its radiance field networks learned to integrate head pose, viewing directions, and latent codes into rendered outputs.

\noindent\textbf{AD-NeRF}~\cite{adnerf} is another NeRF-based framework for talking head synthesis, especially capable of rendering outputs conditioned on new audio inputs.
Starting with the provided pre-trained model, we fine-tuned the head model for 100k iterations using 2048 random rays per gradient step, 64 coarse and 128 fine samples per ray. This was followed by 300k iterations for torso optimization with 1024 random rays per optimization step.

\noindent\textbf{INSTA}~\cite{insta} facilitates fast training of talking head synthesis by leveraging grid-based representations. The politician avatars were generated using 33k iterations on preprocessed avatar datasets.
\begin{table*}[t!]
    \centering
    \resizebox{0.99\linewidth}{!}{
    \begin{tabular}{c|cc|cc|cc|cc|cc|cc|cc|cc|cc}
    \toprule
    & \multicolumn{18}{c}{LLFF} \\
    & \multicolumn{2}{c|}{fern} & \multicolumn{2}{c|}{flower} & \multicolumn{2}{c|}{fortress} & \multicolumn{2}{c|}{horns} & \multicolumn{2}{c|}{leaves} & \multicolumn{2}{c|}{orchids} & \multicolumn{2}{c|}{room} & \multicolumn{2}{c|}{trex} & \multicolumn{2}{c}{Avg.} \\
    & PSNR & SSIM & PSNR & SSIM & PSNR & SSIM & PSNR & SSIM & PSNR & SSIM & PSNR & SSIM & PSNR & SSIM & PSNR & SSIM & PSNR & SSIM \\
    \midrule
    NeRF & 24.66 & 0.765 & 27.12 & 0.817 & 30.72 & 0.868 & 26.43 & 0.788 & 20.66 & 0.680 & 20.34 & 0.631 & 31.19 & 0.933 & 25.70 & 0.854 & \textbf{25.85} & \textbf{0.792} \\
    Instant-NGP & 24.26 & 0.799 & 23.79 & 0.764 & 28.44 & 0.876 & 21.44 & 0.703 & 13.33 & 0.218 & 17.12 & 0.567 & 31.64 & 0.940 & 23.02 & 0.822 & \textbf{22.88} & \textbf{0.711} \\
    Mip-NeRF 360 & 25.46 & 0.849 & 28.52 & 0.879 & 31.87 & 0.914 & 28.71 & 0.902 & 21.01 & 0.770 & 20.35 & 0.682 & 33.50 & 0.962 & 27.48 & 0.922 & \textbf{27.11} & \textbf{0.860} \\
    DVGO & 25.27 & 0.822 & 27.77 & 0.858 & 30.16 & 0.873 & 26.93 & 0.850 & 21.33 & 0.766 & 20.36 & 0.698 & 30.37 & 0.932 & 26.08 & 0.892 & \textbf{26.03} & \textbf{0.836} \\
    \bottomrule
    \end{tabular}
    }
    \resizebox{0.99\linewidth}{!}{
    \begin{tabular}{c|cc|cc|cc|cc|cc|cc|cc|cc}
    \toprule
    & \multicolumn{16}{c}{Mip 360} \\
    & \multicolumn{2}{c|}{bicycle} & \multicolumn{2}{c|}{bonsai} & \multicolumn{2}{c|}{counter} & \multicolumn{2}{c|}{garden} & \multicolumn{2}{c|}{stump} & \multicolumn{2}{c|}{kitchen} & \multicolumn{2}{c|}{livingroom} & \multicolumn{2}{c}{Avg.} \\
    & PSNR & SSIM & PSNR & SSIM & PSNR & SSIM & PSNR & SSIM & PSNR & SSIM & PSNR & SSIM & PSNR & SSIM & PSNR & SSIM \\
    \midrule
    NeRF & 20.83 & 0.354 & 25.85 & 0.705 & 25.11 & 0.714 & 22.08 & 0.424 & 21.76 & 0.372 & 24.72 & 0.611 & 27.47 & 0.787 & \textbf{23.97} & \textbf{0.567} \\
    Instant-NGP & 22.21 & 0.490 & 30.28 & 0.885 & 26.42 & 0.786 & 24.56 & 0.662 & 23.66 & 0.573 & 28.49 & 0.820 & 29.26 & 0.847 & \textbf{26.41} & \textbf{0.723} \\
    Mip-NeRF 360 & 24.31 & 0.691 & 33.40 & 0.938 & 29.45 & 0.888 & 26.88 & 0.817 & 26.36 & 0.749 & 31.99 & 0.919 & 31.47 & 0.908 & \textbf{29.12} & \textbf{0.844} \\
    Zip-NeRF & 25.82 & 0.779 & 34.68 & 0.950 & 29.08 & 0.900 & 28.03 & 0.863 & 27.33 & 0.793 & 32.21 & 0.929 & 32.99 & 0.926 & \textbf{30.02} & \textbf{0.877} \\
    \bottomrule
    \end{tabular}
    }
    \resizebox{0.99\linewidth}{!}{
    \begin{tabular}{c|cc|cc|cc|cc||c|cc|cc|cc|cc}
    \toprule
    & \multicolumn{8}{c||}{Faces} & & \multicolumn{8}{c}{Politicians} \\
    & \multicolumn{2}{c|}{person1} & \multicolumn{2}{c|}{person2} & \multicolumn{2}{c|}{person3} & \multicolumn{2}{c||}{Avg.} & & \multicolumn{2}{c|}{biden} & \multicolumn{2}{c|}{justin} & \multicolumn{2}{c|}{obama} & \multicolumn{2}{c}{Avg.} \\
    & PSNR & SSIM & PSNR & SSIM & PSNR & SSIM & PSNR & SSIM & & PSNR & SSIM & PSNR & SSIM & PSNR & SSIM & PSNR & SSIM \\
    \midrule
    NeRFace & 22.73 & 0.898 & 24.43 & 0.883 & 28.91 & 0.936 & \textbf{25.36} & \textbf{0.906} &
    INSTA & 22.51 & 0.853 & 28.22 & 0.941 & 27.29 & 0.934 & \textbf{26.01} & \textbf{0.909} \\
    AD-NeRF & 21.55 & 0.858 & 34.00 & 0.941 & 29.59 & 0.921 & \textbf{28.38} & \textbf{0.906} &
    SplattingAvatar & 30.62 & 0.959 & 26.06 & 0.940 & 29.88 & 0.958 & \textbf{28.85} & \textbf{0.952} \\
    \bottomrule
    \end{tabular}
    }
    \caption{Rendering fidelity of 3D-Rends across all scenes. PSNR and SSIM scores are reported (higher scores indicate better quality). Averages across scenes within the same division are highlighted in \textbf{bold}.}
    \label{tab:psnr_ssim}
\end{table*}

\noindent\textbf{SplattingAvatar}~\cite{splattingavatar} achieves realistic and computationally efficient renderings through the disentanglement of appearance and mesh geometry. The preprocessing pipeline includes reconstruction of 3D head models, portrait matting, and face parsing for each subject. Training a single head requires 30k iterations.

\noindent\textbf{SPIn-NeRF}~\cite{spinnerf} performs object removal by jointly segmenting and inpainting a neural radiance field. We adopt an Instant-NGP backbone and fit each inpainted scene for about 10k iterations.

\noindent\textbf{GaussianEditor}~\cite{gaussianeditor} performs object removal on a 3D Gaussian Splatting scene by semantically tracing the target Gaussians, deleting them, and inpainting the exposed region. The 3D scene is optimized for 1.5k steps.

\noindent\textbf{Instruct-NeRF2NeRF}~\cite{in2n} edits a reconstructed NeRF from a text instruction by iteratively re-rendering training views, editing them with InstructPix2Pix. We use the \texttt{nerfstudio} implementation and optimize for 15k iterations.

\noindent\textbf{Instruct-GS2GS}~\cite{igs2gs} is the 3D Gaussian Splatting counterpart of Instruct-NeRF2NeRF. We first reconstruct the base scene for 20k iterations, then run 7.5k edit iterations.

\subsection{Training and Editing Costs}
\cref{tab:gputime} lists the GPU time required to train each scene and to perform each edit when constructing the 3D-Rends and 3D-Fakes datasets. The experiments were conducted on a single NVIDIA GeForce RTX 4080.

\begin{table*}[t!]
    \centering
    \label{tab:llff}
    \resizebox{0.9\linewidth}{!}{
    \begin{tabular}{c|cc|cc|cc|cc|cc|cc|cc|cc|cc}
    \toprule
    & \multicolumn{18}{c}{LLFF} \\
    & \multicolumn{2}{c|}{fern} & \multicolumn{2}{c|}{flower} & \multicolumn{2}{c|}{fortress} & \multicolumn{2}{c|}{horns} & \multicolumn{2}{c|}{leaves} & \multicolumn{2}{c|}{orchids} & \multicolumn{2}{c|}{room} & \multicolumn{2}{c|}{trex} & \multicolumn{2}{c}{Avg.} \\
    & Acc & AP & Acc & AP & Acc & AP & Acc & AP & Acc & AP & Acc & AP & Acc & AP & Acc & AP & Acc & AP \\
    \midrule
    NeRF & 100 & 100 & 100 & 100 & 96.43 & 91.67 & 100 & 100 & 100 & 100 & 100 & 100 & 83.33 & 92.42 & 85.45 & 100 & \textbf{95.65} & \textbf{98.01} \\
    Instant-NGP & 95.00 & 100 & 100 & 100 & 88.10 & 49.86 & 80.00 & 88.71 & 100 & 100 & 100 & 100 & 50.00 & 72.84 & 85.45 & 100 & \textbf{87.32} & \textbf{88.93} \\
    Mip-NeRF 360 & 100 & 100 & 97.06 & 92.67 & 98.81 & 87.34 & 83.87 & 56.30 & 100 & 100 & 100 & 100 & 83.33 & 100 & 83.64 & 42.75 & \textbf{93.34} & \textbf{84.88} \\
    DVGO & 100 & 100 & 100 & 100 & 97.62 & 83.57 & 95.16 & 100 & 100 & 100 & 100 & 100 & 93.90 & 100 & 85.45 & 100 & \textbf{96.52} & \textbf{97.95} \\
    \bottomrule
    \end{tabular}
    }
    \resizebox{0.9\linewidth}{!}{
    \begin{tabular}{c|cc|cc|cc|cc|cc|cc|cc|cc}
    \toprule
    & \multicolumn{16}{c}{Mip 360} \\
    & \multicolumn{2}{c|}{bicycle} & \multicolumn{2}{c|}{bonsai} & \multicolumn{2}{c|}{counter} & \multicolumn{2}{c|}{garden} & \multicolumn{2}{c|}{stump} & \multicolumn{2}{c|}{kitchen} & \multicolumn{2}{c|}{livingroom} & \multicolumn{2}{c}{Avg.} \\
    & Acc & AP & Acc & AP & Acc & AP & Acc & AP & Acc & AP & Acc & AP & Acc & AP & Acc & AP \\
    \midrule
    NeRF & 100 & 100 & 98.12 & 99.05 & 99.17 & 100 & 100 & 100 & 100 & 100 & 98.57 & 100 & 92.44 & 98.70 & \textbf{98.33} & \textbf{99.68} \\
    Instant-NGP & 100 & 100 & 99.14 & 99.62 & 99.58 & 98.03 & 100 & 100 & 100 & 100 & 98.75 & 81.43 & 77.68 & 58.25 & \textbf{96.45} & \textbf{91.05} \\
    Mip-NeRF 360 & 91.81 & 86.88 & 93.84 & 93.26 & 96.88 & 94.44 & 85.48 & 88.35 & 100 & 100 & 94.09 & 78.69 & 76.37 & 17.92 & \textbf{91.21} & \textbf{79.93} \\
    Zip-NeRF & 72.22 & 48.47 & 85.27 & 48.44 & 96.88 & 98.46 & 84.69 & 85.91 & 100 & 100 & 94.62 & 63.67 & 57.61 & 25.27 & \textbf{84.47} & \textbf{67.17} \\

    \bottomrule
    \end{tabular}
    }
    \resizebox{0.9\linewidth}{!}{
    \begin{tabular}{c|cc|cc|cc|cc||c|cc|cc|cc|cc}
    \toprule
    & \multicolumn{8}{c||}{Faces} & & \multicolumn{8}{c}{Politicians} \\
    & \multicolumn{2}{c|}{person1} & \multicolumn{2}{c|}{person2} & \multicolumn{2}{c|}{person3} & \multicolumn{2}{c||}{Avg.} & & \multicolumn{2}{c|}{biden} & \multicolumn{2}{c|}{justin} & \multicolumn{2}{c|}{obama} & \multicolumn{2}{c}{Avg.} \\
    & Acc & AP & Acc & AP & Acc & AP & Acc & AP & & Acc & AP & Acc & AP & Acc & AP & Acc & AP \\
    \midrule
    NeRFace & 99.65 & 99.99 & 92.50 & 98.05 & 94.17 & 100 & \textbf{95.44} & \textbf{99.35} &
    INSTA & 100 & 100 & 100 & 100 & 100 & 100 & \textbf{100} & \textbf{100} \\
    AD-NeRF & 100 & 100 & 94.83 & 100 & 100 & 100 & \textbf{98.28} & \textbf{100} &
    SplattingAvatar & 100 & 100 & 100 & 100 & 100 & 100 & \textbf{100} & \textbf{100} \\
    \bottomrule
    \end{tabular}
    }
    \caption{Real-vs-rendered detection performance of 3D-Forensics on \textbf{3D-Rends} under cross-method evaluation across all scenes. Accuracy (Acc) and Average Precision (AP) scores are reported. Averages across scenes within the same division are highlighted in \textbf{bold}.}
    \label{tab:cross_method_scenes_acc}
\end{table*}

\begin{table}[t!]
    \centering
    \resizebox{\linewidth}{!}{
    \begin{tabular}{l|cc|cc|cc}
    \toprule
    & \multicolumn{2}{c|}{Scene 1} & \multicolumn{2}{c|}{Scene 2} & \multicolumn{2}{c}{Avg.} \\
    Method & Acc & AP & Acc & AP & Acc & AP \\
    \midrule
    \multicolumn{7}{l}{\textit{Object-removal}} \\
    SPIn-NeRF \scriptsize(hat, statue)      & 100.00 & 100.00 & 75.42 & 96.09 & \textbf{87.71} & \textbf{98.05} \\
    GaussianEditor \scriptsize(horns, trex) & 100.00 & 100.00 & 100.00 & 100.00 & \textbf{100.00} & \textbf{100.00} \\
    \midrule
    \multicolumn{7}{l}{\textit{Instruction-edit}} \\
    Instruct-NeRF2NeRF \scriptsize(face, bear) & 94.36 & 99.34 & 95.31 & 99.79 & \textbf{94.84} & \textbf{99.56} \\
    Instruct-GS2GS \scriptsize(face, bear)     & 88.59 & 97.52 & 87.76 & 94.59 & \textbf{88.18} & \textbf{96.06} \\
    \midrule
    \multicolumn{7}{l}{\textit{Face-swap}} \\
    INSTA \scriptsize(biden, justin)           & 83.00 & 93.03 & 87.07 & 98.25 & \textbf{85.04} & \textbf{95.64} \\
    SplattingAvatar \scriptsize(biden, justin) & 95.64 & 97.85 & 100.00 & 100.00 & \textbf{97.82} & \textbf{98.93} \\
    \bottomrule
    \end{tabular}
    }
    \caption{Rendered-vs-edited detection performance of 3D-Forensics on \textbf{3D-Fakes} under cross-scene evaluation. The scene names are given in parentheses. Accuracy (Acc) and Average Precision (AP) are reported, with per-method averages in \textbf{bold}.}
    \label{tab:cross_scene_edits}
\end{table}

\subsection{Rendering Fidelity of 3D-Rends}
We provide two metrics to quantify the quality of NeRF/3DGS-rendered images in the 3D-Rends dataset.
The peak signal-to-noise ratio (PSNR) and structural similarity index measure (SSIM) are reported as image quality assessments.
\cref{tab:psnr_ssim} shows PSNR and SSIM for each scene generated by each NeRF/3DGS variant.
Note that higher scores indicate greater similarity to the corresponding ground truth image for both metrics.
The majority of both natural and facial scenes achieve over 25 dB in PSNR and 0.8 in SSIM, indicating that the 3D-Rends dataset consists of high-fidelity NeRF/3DGS-rendered images.

\begin{figure*}[t]
    \centering
    \begin{subfigure}{\textwidth}
        \centering
        \includegraphics[width=0.93\textwidth]{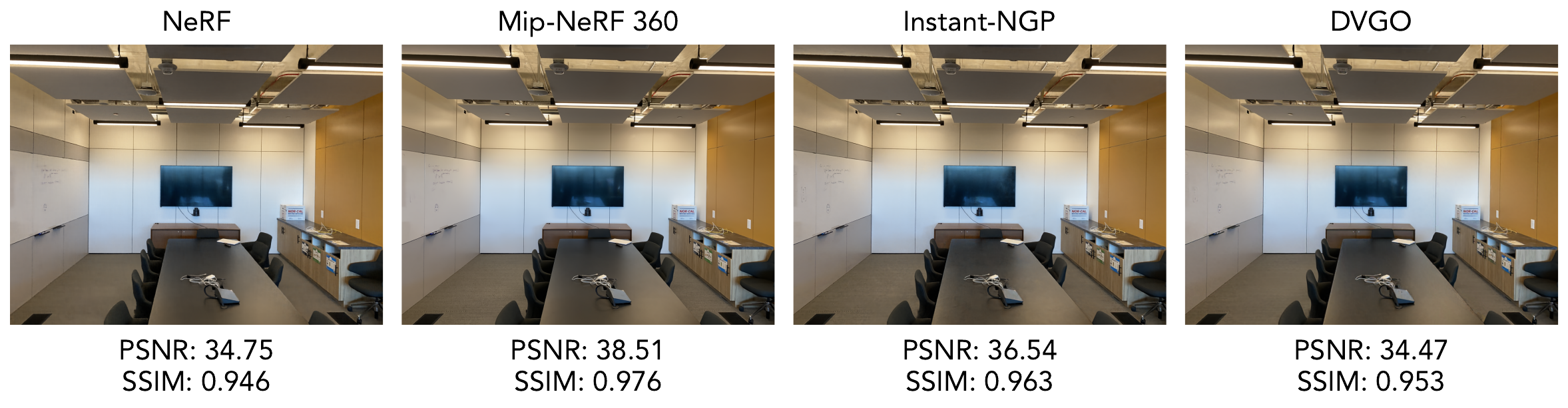}
    \end{subfigure}
    \vspace{1mm} %
    \begin{subfigure}{\textwidth}
        \centering
        \includegraphics[width=0.93\textwidth]{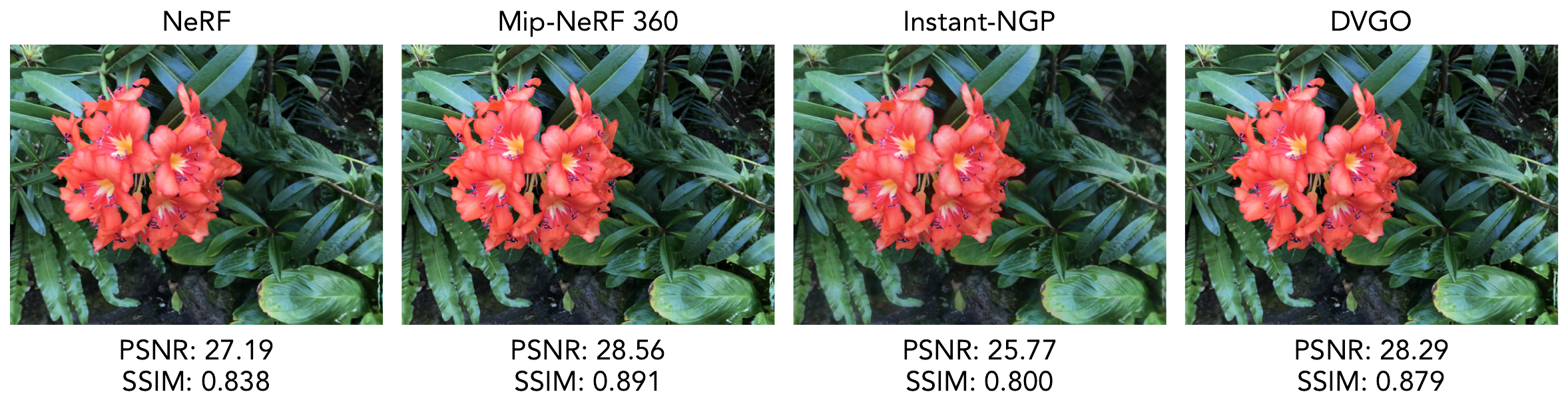}
    \end{subfigure}
    \vspace{1mm}
    \begin{subfigure}{\textwidth}
        \centering
        \includegraphics[width=0.93\textwidth]{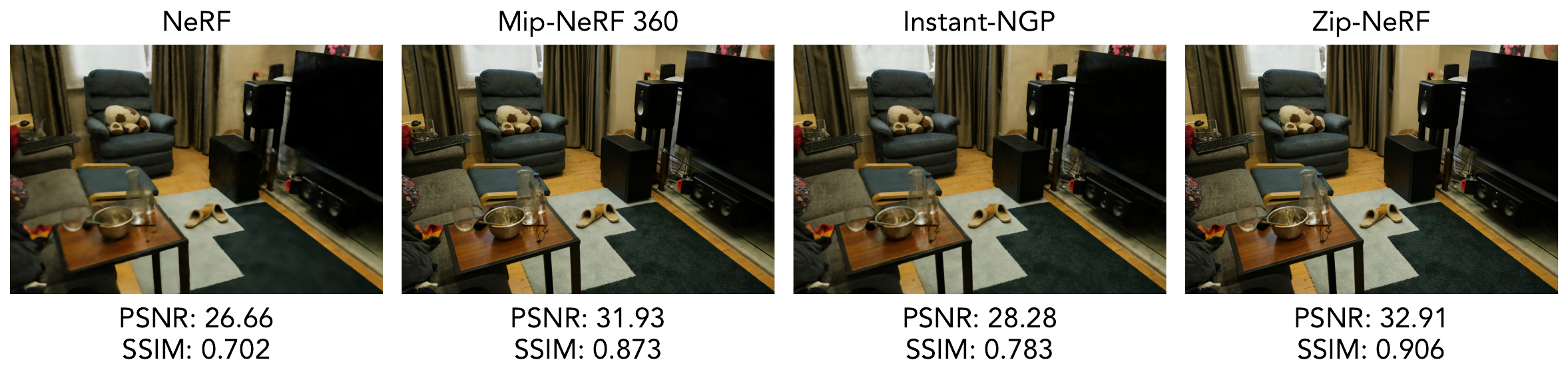}
    \end{subfigure}
    \vspace{1mm}
    \begin{subfigure}{\textwidth}
        \centering
        \includegraphics[width=0.93\textwidth]{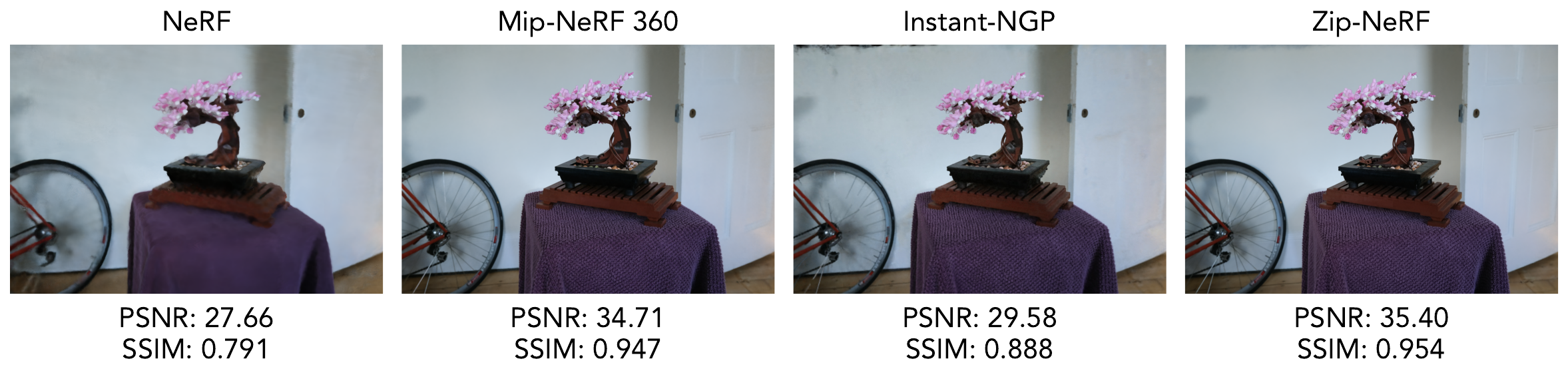}
    \end{subfigure}
    \vspace{1mm}
    \begin{subfigure}{\textwidth}
        \centering
        \includegraphics[width=0.83\textwidth]{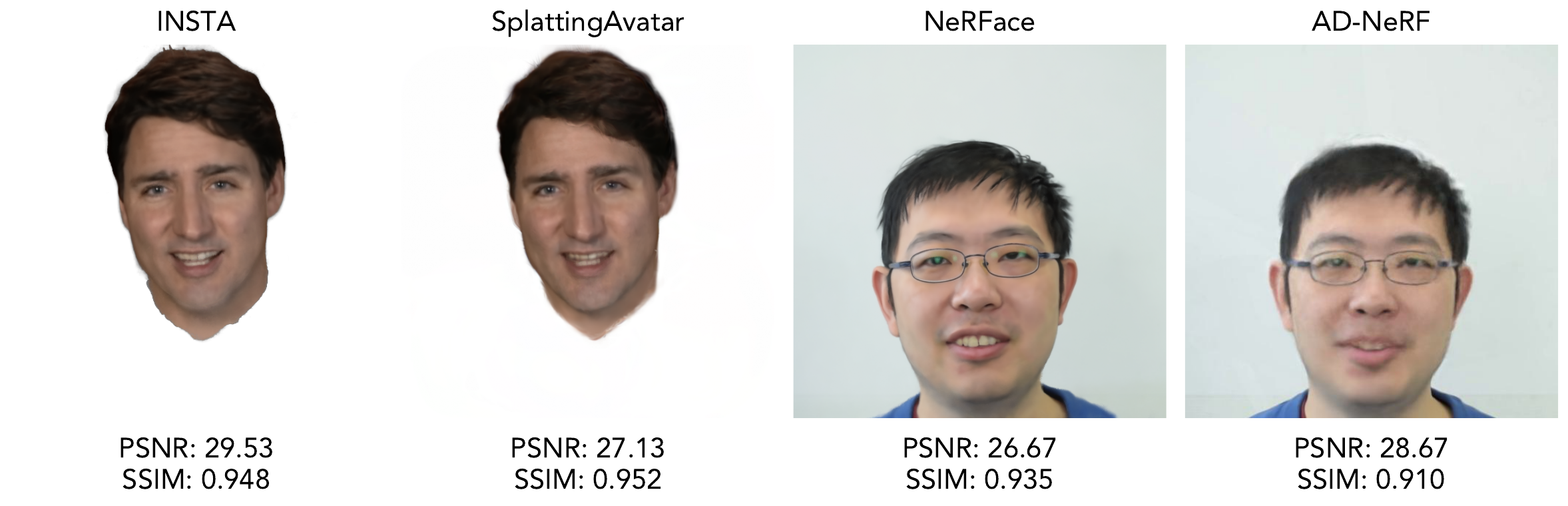}
    \end{subfigure}
    \caption{Exemplar NeRF/3DGS-rendered images. All displayed images are included in 3D-Rends's rendered imagery.}
    \label{fig:more_samples}
\end{figure*}

\begin{figure*}[t!]
  \centering
    \includegraphics[width=0.98\linewidth, trim={0.2cm 0.2cm 0.2cm 0.2cm}, clip]{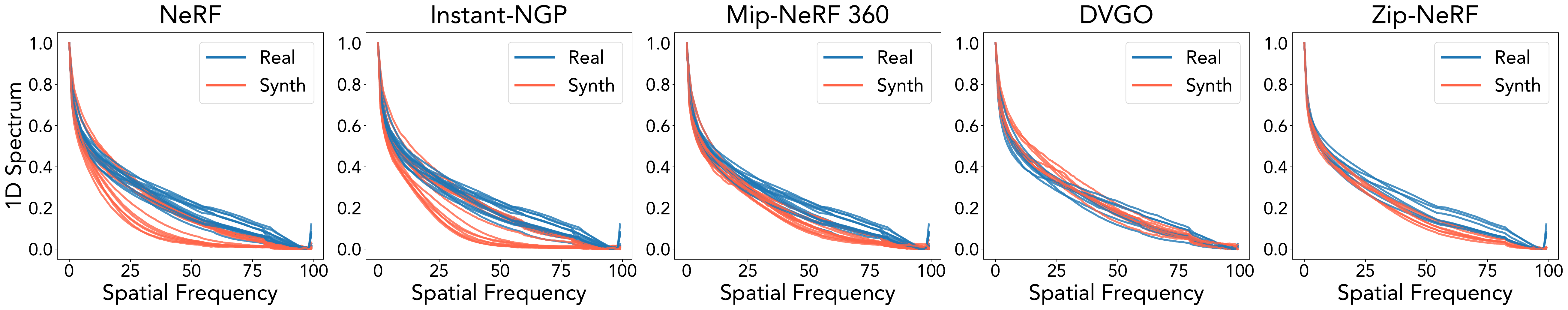}
   \caption{Spectral distribution comparisons between real (captured by cameras) and synthesized imagery (rendered from NeRF-variants). Scene-averaged spectral distributions for all included NeRF-based methods are shown.}
   \label{fig:dist_all_methods}
\end{figure*}

\begin{figure}[t!]
  \centering
    \includegraphics[width=0.9\linewidth, trim={0.1cm 0.2cm 0.2cm 0cm}, clip]{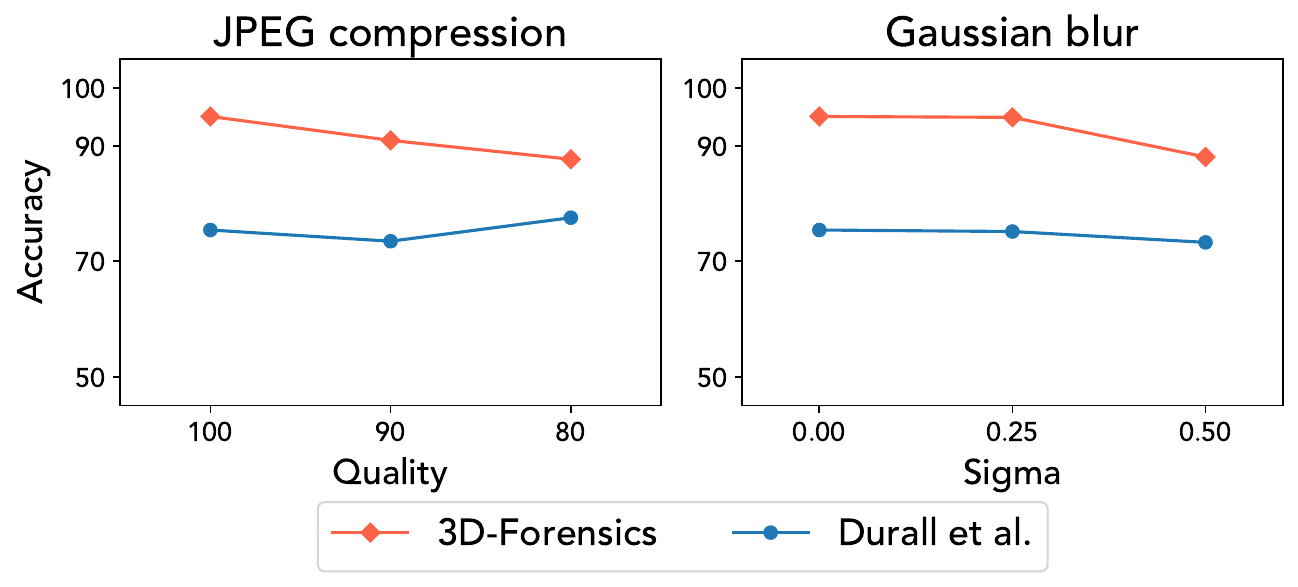}
   \caption{Robustness to JPEG compression (left) and Gaussian blur (right). The mean accuracy of cross-method evaluation across all scenes is compared with the second-best baseline~\cite{upconv}.}
   \label{fig:robustness}
\end{figure}

\begin{table*}[t!]
\centering
\resizebox{\linewidth}{!}{
\begin{tabular}{lccccccccccc|c}
\toprule
& Type & Metrics & NeRF & \makecell{Instant-\\NGP} & \makecell{Mip-NeRF\\360} & DVGO & Zip-NeRF & NeRFace & AD-NeRF & INSTA & \makecell{Splatting-\\Avatar} & Avg. \\
\midrule
\multirow{2}{*}{Wang~\etal~\cite{cnndet}} & \multirow{2}{*}{image} & Acc & 60.26 & 53.57 & 50.99 & 50.00 & 51.42 & 50.12 & 50.09 & 50.00 & 50.13 & 51.84 \\
& & AP & 80.63 & 59.74 & 37.73 & 61.05 & 27.07 & 86.44 & 98.17 & 70.57 & 81.19 & 66.95 \\
\midrule
\multirow{2}{*}{Ojha~\etal~\cite{unidet}} & \multirow{2}{*}{image} & Acc & 94.86 & 80.59 & 70.72 & 76.96 & 67.17 & 73.42 & 50.83 & 64.86 & 61.38 & 71.20 \\
& & AP & 95.17 & 88.96 & 70.55 & 83.58 & 51.34 & 99.96 & 94.75 & 95.59 & 72.71 & 83.62 \\
\midrule
\multirow{2}{*}{Tan~\etal~\cite{npr}} & \multirow{2}{*}{image} & Acc & 52.72 & 51.05 & 52.72 & 54.17 & 51.06 & 100 & 50.00 & 98.67 & 95.00 & 67.27 \\
& & AP & 42.67 & 30.55 & 40.91 & 44.80 & 30.43 & 100 & 22.44 & 99.79 & 99.02 & 56.74 \\
\bottomrule
\end{tabular}
}
\caption{Detailed detection performance of state-of-the-art universal forgery detectors on the 3D-Rends dataset. Accuracy and Average Precision are reported. Chance performance corresponds to 50\% accuracy.}
\label{tab:universal_detail}
\end{table*}

\section{Additional Experimental Results}
\label{sec:addexp}

\subsection{Per-Scene Results}
\cref{tab:cross_method_scenes_acc} reports the full per-scene cross-method detection performance on the 3D-Rends dataset, summarized by method in \cref{tab:cross_method_comparison} of the main paper. \cref{tab:cross_scene_edits} further reports the full per-scene rendered-vs-edited results on the 3D-Fakes dataset under the cross-scene protocol. This complements the summary in \cref{tab:manip_results} of the main paper.

\subsection{More NeRF/3DGS-Rendered Images}
\cref{fig:more_samples} presents additional qualitative examples from the 3D-Rends dataset.
PSNR and SSIM metrics are computed between each rendered image and its corresponding real image.
The diverse examples suggest that distinguishing NeRF/3DGS-rendered images from real photographs can be challenging, even for human observers.

\subsection{Additional Spectral Distributions}
\cref{fig:dist_all_methods} shows spectral distributions for all evaluated NeRF/3DGS methods, color-coded by real (blue) and synthesized (red) labels. This spectral analysis could also inspire future research aimed at improving the spectral fidelity of NeRF/3DGS renderings to better match the characteristics of real photographs.

\subsection{Robustness to Image Transformations}
We evaluate detection accuracy against NeRF/3DGS-rendered images subjected to post-processing operations such as JPEG compression and Gaussian blur.
These low-level modifications exemplify commonly occurring artifacts during image uploads and downloads on the web.
We present the mean accuracy of cross-evaluation results across the scenes, comparing our approach with the spectral distribution-based method~\cite{upconv}, which achieved the second-best performance.

As illustrated in \cref{fig:robustness}, both methods demonstrate robust accuracy on increased levels of image transformations, even without being trained on images with JPEG compression or Gaussian blur.
Our method consistently outperforms the spectral distribution-based approach by maintaining higher accuracy under varying transformation intensities. This advantage stems from leveraging spectral augmentations such as jittering, scaling, and window slicing, enabling the model to effectively learn and adapt to fine-grained spectral variations.

\subsection{Detailed Results of Universal Forgery Detection}
State-of-the-art universal forgery detectors~\cite{cnndet, unidet, code} have demonstrated the ability to classify images generated by unseen GANs and diffusion models as synthetic, showcasing their generalizability.
However, we found that these detectors struggle to identify NeRF/3DGS-rendered images under similar conditions (\ie unknown NeRF/3DGS-based models).
\cref{tab:universal_detail} presents detailed detection results for each NeRF/3DGS variant, complementing the summary in \cref{tab:universal}.
Notably, none of the listed universal forgery detectors effectively classify NeRF/3DGS-rendered images across all variants, even though they perform well on specific methods (\eg NeRF and Instant-NGP for Ojha~\etal~\cite{unidet} and NeRFace, INSTA, and SplattingAvatar for Tan~\etal~\cite{npr}).
With the shift in generative models from 2D to 3D and its photorealistic rendering quality, we highlight the importance of identifying unknown NeRF/3DGS-rendered images as a new category of forgery and introduce new benchmark datasets, 3D-Rends and 3D-Fakes.

\section{Limitations and Social Impacts}
\label{sec:limitations}

Recent advancements in NeRF- and 3DGS-based models may inadvertently lead to the misuse of these techniques for malicious purposes.
As a preemptive measure, we propose 3D-Forensics, an effective framework designed to mitigate such threats by discerning malicious images via spectral analysis.
This framework is lightweight, requiring small data samples, model parameters, and computational resources, making it well-suited for deployment on edge devices.

This study is specifically designed to analyze forensic cues in NeRF- and 3DGS-synthesized images by decomposing the problem into two settings: real-vs-rendered detection and rendered-vs-edited detection.
Through these settings, we focus on artifacts arising from 3D rendering itself as well as those introduced by subsequent 3D editing.
We do not explicitly consider CNN-based 3D-aware generative or editing models in this work, since such models may involve upsampling operations, which have been associated with characteristic artifacts in prior studies.
Nevertheless, as recent generative models increasingly aim to synthesize 3D-consistent images and videos, forensic methods should be further extended to cover a broader range of 3D-aware generation and manipulation paradigms.

Another limitation is the possibility of adaptive attacks.
Malicious actors may attempt to jointly optimize the 3D representation and spectral distributions to bypass spectral detection, which could potentially undermine the effectiveness of the proposed method.
To facilitate future research on such challenges, we release the 3D-Rends and 3D-Fakes datasets, comprised of various advanced NeRF- and 3DGS-based models.
This dataset provides a benchmark for evaluating detection performance on rendered and edited images and supports the extension and refinement of future detection strategies.

\end{document}